%% file: main.tex
\documentclass{fairmeta}

\usepackage{amsmath,amssymb}
\usepackage{wrapfig}
\usepackage{algorithm}
\usepackage[noend]{algpseudocode}
\usepackage{tabularx}
\usepackage{fvextra}

\newcommand{\methodname}{{\mdseries\texttt{Meta-Rubrics}}}
\definecolor{rliableolive}{HTML}{BBCC33}

\tcbset{
  aibox/.style={
    width=\linewidth,
    top=7pt,
    bottom=2pt,
    colback=metablue!6!white,
    colframe=black,
    colbacktitle=black,
    enhanced,
    center,
    attach boxed title to top left={yshift=-0.1in,xshift=0.15in},
    boxed title style={boxrule=0pt,colframe=white},
  }
}
\newtcolorbox{AIbox}[2][]{aibox,title=#2,#1}

\newtcolorbox{promptbox}[2][]{
  enhanced,
  breakable,
  colback=rliableolive!13!white,
  colframe=black,
  fonttitle=\bfseries,
  title=#2,
  #1
}

\newcommand{\papertitle}{Meta-Rubrics: Learning to Discover Rubrics at Deployment for Efficient Task Adaptation}
\title{\papertitle}

\author[1,2,*]{Anikait Singh}
\author[2]{Chelsea Finn}
\author[3]{Aviral Kumar}
\author[1]{Remi Munos}

\affiliation[1]{Meta Superintelligence Labs}
\affiliation[2]{Stanford University}
\affiliation[3]{Carnegie Mellon University}

\contribution[*]{Work done at Meta}

\abstract{\input{sections/abstract}}

\correspondence{Anikait Singh at \email{anikait@stanford.edu}}

\hypersetup{
  pdftitle={\papertitle},
  pdfauthor={Anikait Singh, Chelsea Finn, Aviral Kumar, Remi Munos}
}

\begin{document}

\maketitle

\input{sections/intro}
\input{sections/methods}
\input{sections/experiments}
\input{sections/relwork}
\input{sections/discussion}

\clearpage
\bibliographystyle{assets/plainnat}
\bibliography{references}

\clearpage
\beginappendix
\input{sections/appendix}

\end{document}

%% file: sections/abstract.tex
Large language model (LLM) agents are increasingly deployed in open-ended environments where task objectives are under-specified and no task-specific evaluator is available. Reinforcement learning (RL) and inference-time search have driven major gains in verifiable domains such as math and coding, but these gains rely on a verification–generation (VG) gap: checking a solution is easier than producing one.
In open-ended tasks, however, this gap cannot be assumed, because a verifier must first infer what constitutes success.
This raises a central question: can an agent construct or widen such a gap at deployment time from a small amount of environment interaction and use this gap to aid policy adaptation?
We formulate this as a reward discovery setting and propose a framework, \methodname{}, which infers a reward function, represented as a natural-language rubric, which can accurately assign credit to guide policy behavior at deployment time.
In this framework, a rubric generator infers task-specific evaluation criteria, and an LLM judge applies these criteria to produce scalar scores and criterion-level feedback for candidate trajectories. The generator and judge are jointly optimized with RL over branched rollouts
so that induced scores recover oracle reward orderings on held-out trajectories. At deployment time, this inferred reward can rank candidate responses or supply a signal for lightweight policy optimization with RL. We evaluate \methodname{} on user simulation in Human-LM
and curating data for a language model for an unseen task with a fixed fine-tuning budget. In both settings, \methodname{} outperforms the highest non-oracle adaptation approaches
such as in-context learning, evolutionary search, and rubric-based fine-tuning baselines.

%% file: sections/intro.tex
\vspace{-0.15cm}
\section{Introduction}
\vspace{-0.15cm}
Large language models (LLMs) are increasingly being used in environments where they must adapt, \emph{during deployment}, to tasks, interfaces, and objectives that were not encountered during training. In these settings, their ability to generalize has been largely driven by web-scale pre-training and diverse, high-quality post-training data~\citep{kimiteam2026kimik3openfrontier}. This has been supplemented with models leveraging test-time compute~\citep{openai2024learning}, which has enabled these models to utilize the inference budget to chain longer and more sophisticated behaviors~\citep{setlur2025e3learningexploreenables} that can be used to adapt to an unseen task. However, this form of adaptation is effective only when the target task is well covered by the training distribution or explicitly specified at test time~\citep{zahavy2026position}. Many real-world tasks are instead open-ended: their objectives are under-specified, feedback is sparse, and no task-specific evaluator is readily available. Humans can still adapt in these settings by inferring latent objectives from their limited experience in a new environment and adapt their behavior accordingly~\citep{Allen_2020}. Can LLM agents similarly infer \emph{what should be optimized} in a novel environment and then use that inferred objective to adapt at test time?

One instantiation for adaptation in these open-ended settings is to use a small budget of environment interactions with the target environment~\citep{yuksekgonul2026learningdiscovertesttime}, which can steer an agent to align its behavior with the underlying task. The recent family of approaches that utilize environmental interaction focuses on adapting the policy while treating the objective as fixed. One such family is in-context learning (ICL)~\citep{brown2020languagemodelsfewshotlearners}, which conditions autoregressive generation on successful demonstrations supplied in context. However, ICL can require many demonstrations to be effective, and its gains in low-data regimes may be limited~\citep{agarwal2024manyshotincontextlearning}.
A second family is evolutionary search methods~\citep{madaan2023selfrefineiterativerefinementselffeedback, lee2025feedbackdescentopenendedtext, lee2026metaharnessendtoendoptimizationmodel}, which instead improve candidate responses using a history of environmental feedback or model-generated critiques. These methods can be effective when a reliable evaluation signal is available, but their performance is constrained by the quality of that signal. These methods are suboptimal when they optimize against feedback that is unavailable, poorly calibrated, or misaligned with the true objective~\citep{song2026expandingcapabilitiesreinforcementlearning}. Can we use this environment interaction beyond strict policy adaptation to better infer what should be optimized?

One promising alternative is to exploit the verification-generation (VG) gap~\citep{song2025mindgapexaminingselfimprovement,setlur2025e3learningexploreenables}, where for several problems verifying a solution is often easier than generating one from scratch. This \emph{asymmetry} has been successfully leveraged in reinforcement learning settings where a trusted verifier is available, such as mathematics. For novel and underspecified tasks, however, the VG gap may not arise naturally, because the verifier must first identify the properties that define success and assign credit appropriately to distinguish among candidate solutions. This raises a natural question: can we widen the VG gap by inferring a reward function from a small amount of support set of environment interactions from a task and then using the resulting reward signal for subsequent policy adaptation?

\begin{figure}
    \centering
    \includegraphics[width=\linewidth]{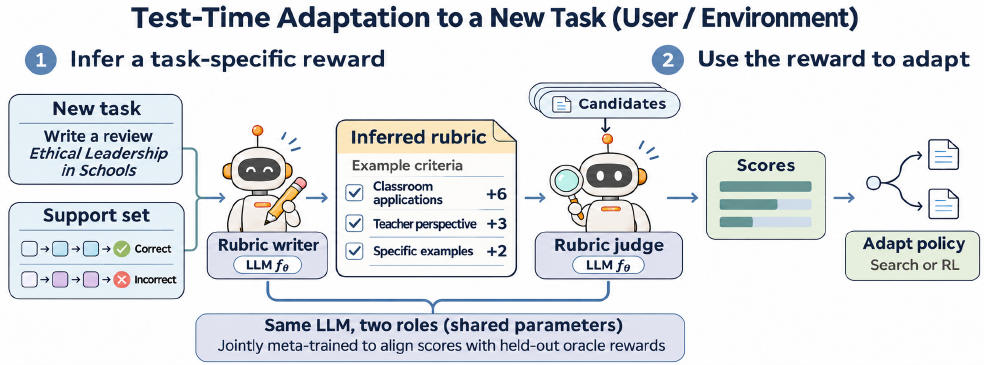}
    \caption{\textbf{Overview of \methodname{}.} Given a small support set of interaction data for a new task, a rubric generator produces task-specific evaluation criteria. An LLM judge applies the rubric to score candidate trajectories. During training, the rubric generator and judge are optimized so that their scores agree with oracle rewards on held-out query trajectories. At test time, the resulting proxy reward guides inference-time search or lightweight reinforcement learning.}
    \label{fig:overview}
    \vspace{-0.5cm}
\end{figure}

We introduce \methodname{}, a framework that formulates reward discovery as a meta learning problem~\citep{yu2019metainversereinforcementlearningprobabilistic}. Rather than fitting a scalar reward model from scratch for every task, an approach that can be sample-inefficient and prone to overfitting, we use the strong semantic priors of LLMs to represent the underlying reward function as a natural-language rubric~\citep{mu2024rulebasedrewardslanguage}. For each task, \methodname{} conditions on a support set of environment interactions, such as demonstrations or reward-labeled trajectories. With this conditioning, a rubric generator produces task-specific criteria, and an LLM judge uses those criteria to assign scores to candidate trajectories. We jointly optimize the rubric generator and judge through reinforcement learning with branched rollouts and an alignment reward so that the induced scores recover the ordering imposed by the oracle reward on a held-out query set.

Once instantiated for a novel task, the discovered proxy reward can support two complementary forms of policy adaptation. First, it can guide \emph{test-time search} by ranking a set of candidate responses and selecting the highest-scoring one.
Second, it can provide a training signal for \emph{test-time reinforcement learning}, enabling lightweight parameter updates, such as low-rank adaptation, directly against the inferred objective. \methodname{} disentangles the problem of discovering a useful task objective from the choice of mechanism used to optimize the policy against it.

We evaluate \methodname{} across two adaptation settings:
(1) user simulation in Amazon Reviews from the Human-LM benchmark~\citep{wu2026humanlmsimulatingusersstate}
and (2) a data-curation task, where an agent is given access to a mid-training corpus, such as Nemotron Cascade SFT~\citep{yang2026nemotroncascade2posttrainingllms}, together with a fixed fine-tuning budget. The agent must select training examples that, when used to fine-tune a target model such as SmolLM2-135M~\citep{allal2025smollm2smolgoesbig}, improve performance (perplexity/negative log likelihood) on a specified downstream benchmark, such as the International Law subset of MMLU-SR~\citep{wang2024mmlusrbenchmarkstresstestingreasoning}. In both settings, \methodname{} obtains the highest non-oracle
scores among the methods we compare, including evolutionary search and parametric reward models. Its scores correlate with the oracle reward at a Spearman correlation of 0.67 in data curation and 0.42 in review generation, rising to 0.63 on the augmented pool.

%% file: sections/methods.tex
\vspace{-0.15cm}
\section{Adaptation at Deployment Time via Reward Discovery}
\vspace{-0.15cm}
\label{sec:objectives}
We study the problem of adaptation to unseen tasks during deployment. As a motivating example throughout this section, consider the domain of user simulation~\citep{wu2026humanlmsimulatingusersstate}, where each task represents a distinct user whose unique writing style and content preferences needs to be emulated (e.g generate a review of a book on Amazon). Our objective is to adapt a model to a new task (e.g user), given access to a sample budget of environment interactions (e.g previous user-written reviews).

\textbf{Problem Setup} We formalize each unseen task (e.g user) $\mu$ at deployment time $t$ as a token-level Markov decision process (MDP), $\mathcal{M}_\mu^t := (S, A, R_{\mu}^t, P)$. Here, $t$ indexes deployment times rather than token positions; the reward may vary across deployment times but is fixed within each adaptation run. A state $s \in S$ encompasses the conditioning context (e.g., the book being reviewed) alongside the text generated thus far. An action $a \in A$ denotes the next token. The reward function $R_{\mu}^t(s,a)$ scores a state--action pair according to the task's preferences at time $t$, such as the alignment of generated text with the user's writing style. The transition dynamics function $P(s' \mid s,a)$ is deterministic, simply appending token $a$ to the current state. Our overarching objective is to recover the optimal, user-specific policy $\pi_{\mu}^{t,*}$ that maximizes expected return under $R_{\mu}^t$.
During test-time adaptation at time $t$, we assume access to a \textbf{small support set}
of environment interactions, $\Psi_\mu^t$. This may manifest as expert demonstrations, $\{y_i\}_{i=1}^N$ where $y_i \sim \pi_\mu^{t,*}(\cdot \mid s_i)$, or as reward-labeled trajectories, $\{(y_i, R_\mu^t(y_i))\}_{i=1}^N$. Here, $R_\mu^t(y_i)$ denotes the trajectory return induced by $R_\mu^t(s,a)$. We define an adaptation policy $\pi_{\mu}^{t,\text{adapt}}(\cdot \vert s, \Psi_\mu^t)$ that conditions on this support set to predict actions in the environment. For the remainder of the paper, we fix a deployment time $t$ and suppress its index. Our experiments evaluate this fixed-reward setting.

\textbf{Towards Policy Adaptation via VG Gap Amplification}
In prior work, the support set facilitates policy adaptation via techniques like in-context learning or evolutionary search. However, to efficiently adapt the policy given the interaction set, these adaptation methods may not be efficient: in-context learning typically yields only marginal gains in low-data regimes~\citep{agarwal2024manyshotincontextlearning},
whereas evolutionary search demands repeated environment interactions to obtain feedback, limiting their applicability in domains without reliable automated evaluators~\citep{novikov2025alphaevolvecodingagentscientific}, which is often costly, time-consuming, or infeasible at scale~\citep{jackson2026realtimerl,trabucco2021conservativeobjectivemodelseffective}.
Can we instead design an alternative optimization paradigm that complements direct policy adaptation?

A promising alternative is to exploit the verification-generation (VG) gap~\citep{song2025mindgapexaminingselfimprovement} to steer policy adaptation toward high-reward trajectories. The VG gap underlies several forms of LLM improvement, from self-verification in chain-of-thought reasoning to running RL against a reward model. We hypothesize that environment interactions can similarly yield an exploitable gap: if a learned, environment-specific verifier is accurate, the model can use it to improve through test-time inference or reinforcement learning. To instantiate this VG gap, we can learn an environment-specific reward model $\hat{R}_{\theta}^{\mu}(s,a)$, using the environment interaction information available for each task as conditioning information. By widening this VG gap, policy adaptation becomes more tractable; the model can leverage this learned verification signal for sustained self-improvement via approaches such as test-time inference and reinforcement learning.

To study whether amplification of the VG gap can be a more efficient strategy for adaptation compared to direct policy adaptation and a population based reward function, we consider a synthetic bandit setting in Appendix~\ref{app:bandit}. In this setting, each bandit task models an individual environment (or user), and observing a subset of $p$ reward-labeled arms reflects the support set $\Psi_\mu$ available at deployment time. By comparing a reward inference model against a direct optimal-action predictor, this synthetic benchmark explicitly tests whether inferring the reward function is more sample-efficient than direct policy inference under limited observations. In this controlled setting, reward inference achieves lower regret than direct action prediction across support sizes, which motivates our broader rubric-learning paradigm for LLM adaptation.

To recover the reward function, we frame the task as a meta-learning problem: rather than training a monolithic global reward model, we condition the model on a small support set of environment interactions (e.g., demonstrations or reward-labeled trajectories) to synthesize a reward function tailored to the target environment. This is equivalent to training a model to ``learn'' to adapt with few-shot examples, and hence, it is an example of meta learning.

Concretely, for each environment, we partition the available interaction data into a support (meta-train) set and a query (meta-test) set. The model leverages the support set to infer the environment-specific reward structure and is subsequently evaluated on its ability to accurately assess responses in the held-out query set. Crucially, we parameterize this reward function as a \textit{rubric}: a set of natural-language criteria~\citep{gunjal2025rubrics, arora2025healthbenchevaluatinglargelanguage} derived from the support set that effectively distinguishes between candidate responses.
This choice is natural as LLMs have a strong prior for generating and utilizing rubrics, enabling a useful prior for the model for further adaptation. This rubric then serves as grounding context for either a judge model (yielding a scalar score) to guide the candidate policy during inference time or further fine-tuning. The core challenge then becomes: how can we optimize a model to write effective rubric and corresponding judge score that can be useful for future policy adaptation?

\begin{AIbox}{Overview of our Adaptation Setting}
We study adaptation to an open-ended environment where the underlying reward function is unknown. We infer the reward function in the form of a natural-language rubric derived from a set of environment interactions, which then steers the policy on new queries from that task.
\end{AIbox}

\vspace{-0.15cm}
\section{What constitutes a good inferred rubric for 
adaptation?}
\vspace{-0.15cm}
\label{sec:reward_learning}

To define an appropriate objective for rubric learning, we begin by considering the role that the inferred reward function must play in downstream policy adaptation. Predictive accuracy on held-out responses is necessary, but not sufficient: the reward function must also provide a reliable and informative optimization signal as the policy changes. We therefore identify three desiderata for an effective rubric: (1) \emph{accurate credit assignment}, (2) \emph{reward generalization}, and (3) a \emph{dense reward signal}. But why are these necessary?

\textbf{Accurate Credit Assignment:} It is necessary for the rubric to distinguish among responses spanning a wide range of quality, including candidates that differ only along subtle stylistic or task-specific dimensions. Rather than merely separating successful responses from unsuccessful ones, the reward function should identify which properties of a response contribute to its quality and reflect these differences in its scores or feedback.

\textbf{Reward Generalization:} It is also important for the inferred reward to remain informative beyond the distribution of responses observed in the support set or produced by the current policy. This property is essential during adaptation because, as the policy improves, it may generate qualitatively novel responses for which the reward model has received little or no direct supervision. Without such extrapolation, reward-guided optimization may only sharpen the existing policy distribution~\citep{huang2024selfimprovementlanguagemodelssharpening} or may be overly prescriptive, picking up on spurious features from the interaction data
rather than enabling genuine improvement beyond it.

\textbf{Dense Reward Signal:} The reward signal should provide graded information about candidate quality, rather than collapsing evaluation into a sparse or binary judgment. Dense scalar scores or targeted natural-language critiques can expose incremental improvements, reduce ambiguity in the search process, and make test-time inference or reinforcement learning substantially more sample-efficient.

For more intuition, we discuss each desideratum in a didactic example in Appendix~\ref{app:didactic}. Taken together, these desiderata characterize a reward function that is not only faithful to the available privileged information, but also useful for steering a changing policy toward increasingly high-quality behavior. How can we translate this into an objective for learning rubrics and candidate judge scores?

\vspace{-0.15cm}
\subsection{Exploring Reward-Learning Objectives}
\label{sec:reward_learning_objective}

We now wish to define a clear optimization objective for reward learning with rubrics. As the desiderata suggest, the goal of rubric learning is not necessarily to recover the exact numerical values of the gold reward. Instead, the learned reward $\hat{r}$ should recover the \emph{structure} of the gold reward function $r^{*}$: which responses are better (credit assignment), how candidate quality varies within a response set (dense reward), and whether these relationships remain stable as the policy changes (extrapolation). This perspective shifts the learning problem from pointwise label fitting toward functional agreement between $\hat{r}$ and $r^{*}$. Our goal is to optimize the rubric writing and judge models using reinforcement learning, defining an effective reward function for optimization.

\begin{wrapfigure}{r}{0.4\textwidth}
    \vspace{-0.8cm}
    \centering
    \includegraphics[width=0.38\textwidth]{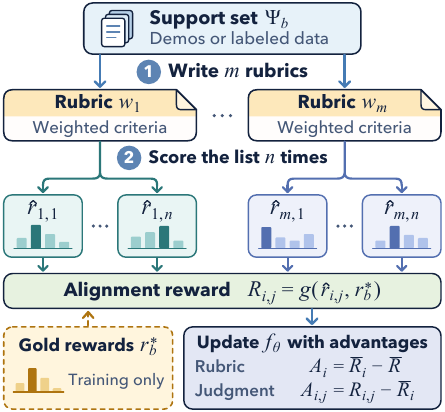}
    \vspace{-0.2cm}
    \caption{\textbf{Training procedure of \methodname{}:} Rubric writing and judge scores are generated with branched rollouts during training.}
    \label{fig:branch}
    \vspace{-0.2cm}
\end{wrapfigure}
\textbf{Optimization Procedure.} We jointly optimize rubric generation and rubric-conditioned scoring using reinforcement learning. We formulate this process as a two-turn cooperative objective. In the first turn, the model generates a rubric conditioned on a set of demonstrations. In the second turn, the model conditions on the generated rubric and the candidate responses to assign a score to each candidate. For simplicity, we use a single model for both rubric writing and judge scoring. During training, as seen in Figure~\ref{fig:branch}, we employ branched rollouts~\citep{kazemnejad2025vinepporefiningcreditassignment} to reduce variance (8 rubrics x 8 judgments): for each problem, we sample $m$ rubrics and produce $n$ rubric-conditioned judgments for each rubric, yielding $m \cdot n$ rubric–judgment trajectories. The resulting predicted scores are compared with the gold rewards to construct a learning signal that jointly updates both stages. Here, we use a listwise judge for efficient optimization, where a judge provides a score for a list of candidates. Advantages are computed per step for branched rollouts.
We then have a self-distillation phase~\citep{shenfeld2026selfdistillationenablescontinuallearning}, where we distill the listwise judge into a point-wise judge for scoring. The remaining question is how to define a reward function that captures the desired structural agreement between the predicted and gold rewards.

\textbf{Objectives for reward function fitting.}
Given predicted and gold reward vectors $\hat{\mathbf{r}}_b$ and
$\mathbf{r}^{*}_b$ for $D$ candidate responses to each of $B$ problems, we jointly fit the rubric writer and judge models using a reward function $g(\cdot)$ that measures the alignment of the predicted and gold rewards:
\begin{equation}
\mathcal{R}_{\mathrm{align}}
= \frac{1}{B} \sum_{b=1}^{B}
g\!\left(\hat{\mathbf{r}}_b, \mathbf{r}^{*}_b\right),
\label{eq:reward_fitting_objective}
\end{equation}
where $g$ can measure numerical calibration, relative ordering, or candidate-selection quality. We use the harmonic best-of-n function (Equation~\ref{eq:harmonic_bok_objective}) as our default reward for reinforcement learning with branched rollouts, since policy adaptation relies on relative credit assignment. This objective directly rewards correct relative ranking and gives graded credit across candidate-set sizes, targeting the credit-assignment and dense-signal desiderata.

Appendix~\ref{app:reward_objectives} details alternative objectives formulations and Appendix~\ref{app:dense_reward} specifies a dense reward formulation for better credit assignment. We summarize \methodname{} in Algorithm~\ref{alg:meta-rubrics}. None of these objectives guarantees extrapolation beyond the candidate sets seen during training, which raises the question of how to enable such extrapolation in the reward model.

\vspace{-0.15cm}
\subsection{Encouraging Generalization via Candidate Augmentation}
\label{sec:policy-augmentation}

The distribution of candidate responses is itself an important part of the reward-learning problem: the inferred rubric is evaluated only on its ability to distinguish among the candidates it is given. This restriction can simplify reward learning, since the rubric need not make reliable distinctions across all possible responses. However, a limited query set can also contain spurious correlations that a rubric exploits without recovering the underlying reward criteria. The rubric must also accommodate the multimodality of the solution space: equally valid responses may follow different strategies, use different intermediate steps, or express the same solution in different ways. For example in the user simulation setting, a user may write a review in many ways, which our rubric should capture.

\begin{figure}
    \centering
    \includegraphics[width=0.9\linewidth]{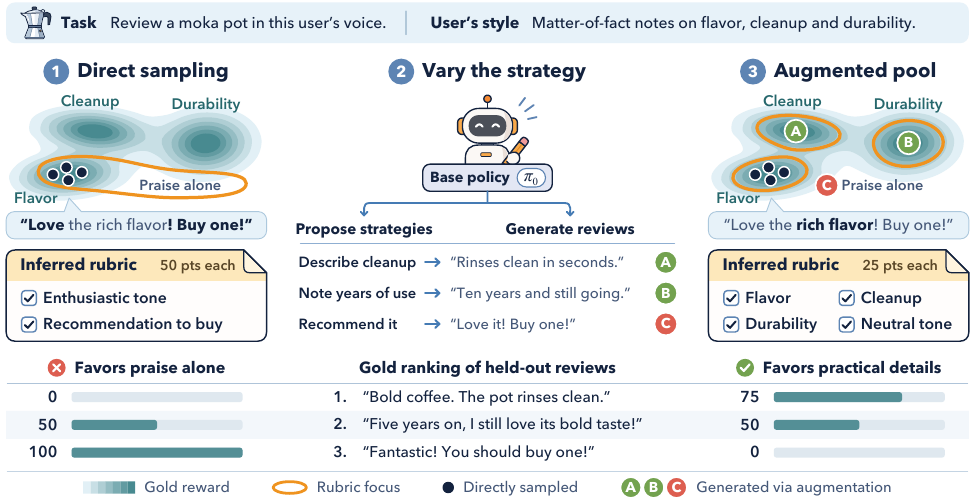}
\caption{\textbf{How candidate augmentation improves credit assignment and generalization.} Consider the task of generating an Amazon review for a Moka Pot. Directly sampling from the base policy $\pi_0$ yields a narrow candidate set, causing the inferred rubric to reward praise alone and misrank held-out reviews. To diversify the candidate pool, we augment the distribution of samples to encourage multiple distinct strategies such as practical notes on cleanup (A) and durability (B). Training on this augmented pool breaks the spurious correlation, allowing the inferred rubric to capture practical details and recover the held-out ranking. }
\vspace{-0.5cm}
    \label{fig:candidate-aug}
\end{figure}

To encourage generalization, we augment the support set with samples spanning a broad but controlled range of qualities, styles, and failure modes as seen in Figure~\ref{fig:candidate-aug}. Candidates that are too similar, or consist only of obvious successes and failures, provide little pressure to recover fine-grained reward criteria. Conversely, substantial differences between the support and query candidate distributions can confound evaluation: poor performance may reflect distribution shift rather than a failure to infer the reward structure. Candidate augmentation therefore aims to construct pools that are diverse enough to probe the inferred rubric, yet comparable enough to support meaningful generalization. Useful additions include hard negatives, near-miss responses, and improved variants produced through refinement.

\textbf{Instantiation of Candidate Augmentation.} We synthetically augment the candidate set by explicitly varying solution strategies, since unconditioned sampling alone may produce limited strategic diversity. Following RLAD~\citep{qu2025rladtrainingllmsdiscover}, we first prompt the base policy to sequentially propose a set of abstractions: concise natural-language descriptions of viable strategies for solving the problem. We then use the same base policy to independently generate a candidate response conditioned on each abstraction. Both stages use the existing policy, without training a separate augmentation model; unlike RLAD, we apply no additional SFT or RL. This procedure serves as one possible instantiation of candidate augmentation for increasing the diversity of responses presented to the rubric learner. We perform this augmentation both during training/test time.

\begin{AIbox}{Overview of Learning Effective Rubric-Based Rewards}
We jointly optimize the rubric writer and judge via branched RL rollouts to align proxy and gold rewards, targeting accurate credit assignment, generalization, and dense feedback. Structured candidate augmentation supports test-time extrapolation.
\end{AIbox}

\vspace{-0.15cm}
\section{Policy Adaptation with an Amplified VG Gap}
\vspace{-0.15cm}
\label{sec:policy_adaptation}
Thus far, we have developed an approach for strengthening the verifier on a target task by inferring an environment-specific rubric and rubric conditioned scoring model. This enables us to distinguish between several candidate samples, which we expect to widen the verification-generation (VG) gap. We now consider how this widened VG gap can support efficient policy adaptation. In particular, we study
two complementary approaches: (1) selecting better responses through test-time inference
and (2) fine-tuning the policy with regularized reinforcement learning using the inferred reward.

\textbf{Test-Time Inference.}
The inferred rubric can be used directly at inference time to select high-quality responses from a set of candidates. One simple approach is Best-of-$N$ search~\citep{snell2024scalingllmtesttimecompute}, in which the policy samples multiple candidate responses and the rubric-conditioned verifier selects the highest-scoring one. The policy may additionally condition on the available demonstrations or other privileged information through in-context learning. This approach requires no parameter updates and therefore provides a lightweight mechanism for adapting the model to the target environment.

\textbf{Policy Adaptation with Regularized Reinforcement Learning.}
Finally, the inferred rubric-based reward can serve as a proxy objective for reinforcement-learning-based policy fine-tuning. Unlike inference-time methods, this approach distills the verifier's preferences into the policy parameters, potentially improving generation without requiring repeated search or refinement at deployment time. However, optimizing against an imperfect learned reward may lead to reward overoptimization or exploitation. We therefore constrain policy updates using regularization techniques such as a KL penalty relative to the initial policy, low-rank adaptation (LoRA) to limit update capacity, and weight decay. Together, these constraints aim to preserve the base policy's capabilities while allowing it to adapt to the task-specific reward.

\begin{AIbox}{Overview of Policy Adaptation Approaches}
We use the inferred rubric to adapt the policy through  two
complementary mechanisms: Best-of-$N$ test-time inference  and regularized RL with the rubric-based reward.
\end{AIbox}

\begin{algorithm}[H]
\small
\caption{\methodname{} Adaptation Framework}
\begin{algorithmic}[1]
\Require Support set $\Psi_\mu$, Base policy $\pi_0$, Meta-trained generator/judge $f_\theta$
\Ensure Task rubric $\mathcal{R}_\mu$, Adapted policy $\pi_{\text{adapted}}$ (or best output $\tau^*$)

\Statex \textbf{// Phase 1: Joint Meta-Training}
\For{each batch $b = 1 \dots B$}
    \State Sample rubrics $\mathcal{R}_b \sim f_\theta(\cdot \mid \Psi_b)$ and listwise scores $\hat{r}_b$ via branched rollouts
    \State Update $\theta$ via RL with alignment reward $\mathcal{R}_{\text{align}} = \frac{1}{B} \sum_b g(\hat{r}_b, r_b^*)$ \hfill--- (Eq.~\ref{eq:reward_fitting_objective})
\EndFor
\State Distill listwise judge $f_\theta$ into pointwise verifier $f_\theta^{\text{pointwise}}$

\Statex \textbf{// Phase 2: Deployment \& Initialization}
\State Freeze $\theta$ and $\pi_0$; deploy to target environment
\State Infer task rubric $\mathcal{R}_\mu \sim f_\theta(\cdot \mid \Psi_\mu)$ using support info $\Psi_\mu$

\Statex \textbf{// Phase 3: Policy Adaptation}
\If{Best-of-$N$ Search}
    \State Sample candidates $\{\tau_i\}_{i=1}^N \sim \pi_0$ and return $\tau^* = \arg\max_i f_\theta^{\text{pointwise}}(\tau_i \mid \mathcal{R}_\mu)$
\ElsIf{Regularized RL}
    \State Update $\pi_\phi$ (via LoRA) against verifier $f_\theta^{\text{pointwise}}(\cdot \mid \mathcal{R}_\mu)$ with KL penalty:
    \begin{equation*}
        \max_\phi \mathbb{E}_{\tau \sim \pi_\phi} \left[ f_\theta^{\text{pointwise}}(\tau \mid \mathcal{R}_\mu) \right] - \beta D_{\text{KL}}(\pi_\phi \parallel \pi_0)
    \end{equation*}
\EndIf
\end{algorithmic}
\label{alg:meta-rubrics}
\end{algorithm}

%% file: sections/experiments.tex
\vspace{-0.15cm}
\section{Experiments}
\vspace{-0.15cm}

We now evaluate whether the reward functions learned by \methodname{} are useful for adapting a policy to previously unseen environments. Our experiments are organized around three questions. \textbf{RQ1} asks whether the learned rubrics improve test-time adaptation over prior baseline approaches by selecting and refining better candidate responses. \textbf{RQ2} asks whether the inferred reward provides a sufficiently reliable signal for direct policy optimization through parameter-efficient fine-tuning. Finally, \textbf{RQ3} examines whether \methodname{} recovers the structure of the underlying reward function, both quantitatively through agreement with oracle rewards and qualitatively through the criteria expressed in its rubrics.

\begin{figure}[t]
    \centering
    \includegraphics[width=0.9\linewidth]{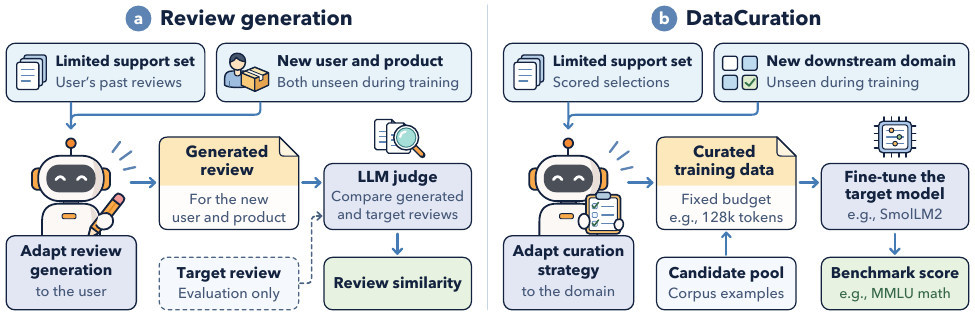}
    \caption{\textbf{Overview of the Reviews and DataCuration domains.} In Reviews (left), a new user's prior reviews guide adaptation to generate a review for an unseen product, evaluated for similarity to the target review. In DataCuration (right), the model curates data within a fixed token budget (e.g., 128k tokens) to fine-tune a target LLM for an unseen benchmark.}
    \label{fig:task}
    \vspace{-0.4cm}
\end{figure}

\textbf{Tasks.} We evaluate \methodname{} across two adaptation domains. First, we build on the book-review setting from HumanLM~\citep{wu2026humanlmsimulatingusersstate}, where the task is to simulate a human user for writing a product review in terms of the style and content. We expand its coverage by removing the book-only filter from the original processing pipeline and incorporating additional Amazon categories, including fashion, appliances, electronics, and beauty. Applying the HumanLM preprocessing procedure to a subset of the data from \citet{hou2024bridging} produces a dataset containing 2{,}160 users (2{,}000 train, 60 val, 100 test). In this domain, the model must adapt to a user and product that were both unseen during training. We note that like HumanLM~\citep{wu2026humanlmsimulatingusersstate}, we validate the adaptation to a new user and product using similarity with an LLM judge proxy to the unseen target review from the target user (which the authors showed had high agreement with human users).
Second, in the \textsc{DataCuration} domain, the model must select or process examples from the Nemotron Cascade mid-training corpus~\citep{yang2026nemotroncascade2posttrainingllms}, subject to a variable token budget per task (e.g., 32k/64k/128k tokens). The curated data is used to fine-tune a target model, such as SmolLM2~\citep{allal2025smollm2smolgoesbig}, for a specified downstream domain or benchmark, such as a mathematics subset of MMLU. Here, the model must adapt its curation strategy to a target domain unseen during training. Both of these are ideal adaptation domains: collecting environment interaction data is hard to do at scale from your test user (e.g human annotations or fine-tuning LLMs) is a costly task, making adaptation with a limited support set necessary. A visualization for each domain is provided in Figure~\ref{fig:task} and further details about the domains are provided in Appendix~\ref{app:data-details}.

\textbf{Baselines.}
We compare against three families of prior approaches. The first comprises policy-adaptation methods that condition, refine, or aggregate responses without learning an explicit task-specific reward: in-context learning (ICL)~\citep{brown2020languagemodelsfewshotlearners}, Self-Refine~\citep{madaan2023selfrefineiterativerefinementselffeedback}, RSA~\citep{venkatraman2026recursiveselfaggregationunlocksdeep}, and Feedback Descent~\citep{lee2025feedbackdescentopenendedtext}, including variants with support-set-conditioned feedback. The second comprises evaluator- and consensus-based selection methods that do not meta-learn task-specific natural-language rubrics: an LLM-as-a-judge~\citep{zheng2023judgingllmasajudgemtbenchchatbot} (\methodname{} without training), population-level reward models trained with cross-entropy (CE) or Bradley--Terry (BT) objectives~\citep{gao2022scalinglawsrewardmodel}, and semantic majority voting~\citep{snell2024scalingllmtesttimecompute, zuo2025ttrl}, where an LLM judge determines equivalence between candidate responses. Finally, ``oracle'' approaches select the highest-reward candidate using the ground truth environmental reward, providing an upper bound for each sampled candidate set. All non-oracle methods share the same base policy, and support-conditioned variants receive the same privileged information. We report \methodname{} both with and without our proposed candidate augmentation, whose sampling configuration matches RSA at depth 1,  to assess the performance of the complete framework and the incremental contribution of augmentation. Each approach uses the same decoding hyperparameters and a standardized token budget for generation and verification as stated in Table~\ref{tab:infhparams} to control for inference compute.

\begin{table}[!htb]
\caption{\textbf{Test-time inference results on Amazon Reviews.} We follow the HumanLM protocol to evaluate \methodname{} using normalized review similarity, outperforming baselines across sample budgets.}
\scriptsize
\centering
\setlength{\tabcolsep}{5pt}
\renewcommand{\arraystretch}{1.15}
\begin{tabular}{@{}l *{6}{c}@{}}
\toprule
\textbf{Method} & 1 & 2 & 4 & 8 & 16 & 32 \\
\midrule

Self-Refine (Base)
& $0.35\;(0.026)$ & $0.31\;(0.026)$ & $0.33\;(0.026)$ & $0.33\;(0.024)$ & $0.32\;(0.023)$ & $0.33\;(0.024)$ \\

Self-Refine (Support)
& $0.35\;(0.023)$ & $0.36\;(0.023)$ & $0.37\;(0.024)$ & $0.37\;(0.023)$ & $0.37\;(0.024)$ & $0.38\;(0.025)$ \\

RSA (Support)
& $0.35\;(0.023)$ & $0.35\;(0.024)$ & $0.36\;(0.024)$ & $0.37\;(0.024)$ & $0.37\;(0.024)$ & $0.37\;(0.025)$ \\

Feedback Descent (Support)
& $0.35\;(0.023)$ & $0.35\;(0.024)$ & $0.36\;(0.024)$ & $0.36\;(0.024)$ & $0.36\;(0.025)$ & $0.35\;(0.025)$ \\

\midrule

LLM Rubric Judge (Base)
& $0.35\;(0.026)$ & $0.35\;(0.026)$ & $0.35\;(0.026)$ & $0.35\;(0.026)$ & $0.36\;(0.026)$ & $0.36\;(0.026)$ \\

LLM Rubric Judge (Support)
& $0.35\;(0.023)$ & $0.37\;(0.024)$ & $0.37\;(0.025)$ & $0.38\;(0.026)$ & $0.39\;(0.027)$ & $\underline{0.39} \;(0.027)$ \\

Fine-Tuned BT RM (Base)
& $0.35\;(0.026)$ & $0.35\;(0.026)$ & $0.35\;(0.026)$ & $0.35\;(0.026)$ & $0.36\;(0.026)$ & $0.36\;(0.026)$ \\

Fine-Tuned BT RM (Support)
& $0.35\;(0.022)$ & $0.35\;(0.022)$ & $0.35\;(0.022)$ & $0.35\;(0.022)$ & $0.36\;(0.022)$ & $0.37\;(0.022)$ \\

Fine-Tuned CE RM (Base)
& $0.35\;(0.026)$ & $0.36\;(0.027)$ & $0.36\;(0.027)$ & $0.36\;(0.027)$ & $0.37\;(0.028)$ & $0.37\;(0.028)$ \\

Fine-Tuned CE RM (Support)
& $0.35\;(0.022)$ & $0.37\;(0.025)$ & $0.38\;(0.027)$ & $0.38\;(0.027)$ & $0.38\;(0.027)$ & $0.38\;(0.028)$ \\

Semantic Maj@k (Base)
& $0.35\;(0.026)$ & $0.35\;(0.026)$ & $0.35\;(0.026)$ & $0.36\;(0.027)$ & $0.36\;(0.027)$ & $0.36\;(0.028)$ \\

Semantic Maj@k (Support)
& $0.35\;(0.022)$ & $0.35\;(0.023)$ & $0.36\;(0.024)$ & $0.36\;(0.025)$ & $0.35\;(0.026)$ & $0.35\;(0.026)$ \\

\midrule

\textbf{Ours (Support)}
& $0.35\;(0.022)$ & $0.38\;(0.025)$ & $0.39\;(0.027)$
& $0.40\;(0.028)$ & $0.41\;(0.028)$ & $\mathbf{0.43}\;(0.021)$ \\

\textbf{Ours (Support + Cand. Aug.)}
& $0.37\;(0.026)$ & $0.48\;(0.020)$ & $0.52\;(0.024)$ & $0.53\;(0.024)$ & $0.54\;(0.026)$ & $\mathbf{0.55}\;(0.026)$ \\

\midrule

Oracle (Base)
& $0.35\;(0.026)$ & $0.41\;(0.029)$ & $0.46\;(0.040)$
& $0.51\;(0.040)$ & $0.56\;(0.029)$ & $0.60\;(0.028)$ \\

Oracle (Support)
& $0.35\;(0.022)$ & $0.43\;(0.025)$ & $0.49\;(0.027)$
& $0.54\;(0.027)$ & $0.58\;(0.026)$ & $0.62\;(0.025)$ \\

Oracle (Support + Cand. Aug.)
& $0.37\;(0.026)$ & $0.53\;(0.029)$ & $0.64\;(0.026)$ & $0.71\;(0.023)$ & $0.76\;(0.027)$ & $0.80\;(0.024)$ \\

\bottomrule
\end{tabular}%
\label{tab:inference}
\end{table}

\textbf{RQ1: Test-Time Inference for Adaptation.}
We first evaluate whether the inferred reward can construct and leverage the verification-generation gap at inference time. For each query, the policy produces up to $k \in \{1,2,4,8,16,32\}$ candidate trajectories. Methods that employ a reward model (e.g LLM judge) score these candidates and return the highest-scoring trajectory, while evolutionary methods (e.g RSA) use the corresponding generation budget to iteratively critique and revise their outputs. Sweeping the number of samples $k$ allows us to understand the efficiency of the adaptation method. Table~\ref{tab:inference} reports the mean normalized similarity score and standard error on Amazon Reviews and Table~\ref{tab:inference-data-curation} on Data Curation. \methodname{} achieves the highest non-oracle mean score at every $k \geq 2$ in both domains. At $k=32$, \methodname{} captures \textbf{30\%} of the oracle headroom and \textbf{75\%} on Amazon Reviews and Data Curation, respectively. With candidate augmentation, this oracle headroom grows to \textbf{42\%} for Amazon Reviews. Because augmentation also improves the candidate pool itself, as the higher oracle shows, this gain reflects both better candidates and better selection during inference time.

\begin{table}[!htb]
  \centering
  \caption{\textbf{Test-time inference results on Data Curation across inference samples.}
  Values are per-panel min--max normalized rewards, with standard errors in
  parentheses.}
  \scriptsize
  \setlength{\tabcolsep}{5pt}
  \renewcommand{\arraystretch}{1.15}
  \begin{tabular}{@{}l *{6}{c}@{}}
  \toprule
  \textbf{Method} & 1 & 2 & 4 & 8 & 16 & 32 \\
  \midrule

  Self-Refine
  & $0.55\;(0.052)$ & $0.68\;(0.066)$ & $0.61\;(0.077)$
  & $0.42\;(0.078)$ & $0.62\;(0.078)$ & $0.50\;(0.076)$ \\

  Self-Refine (Support)
  & $0.68\;(0.033)$ & $0.76\;(0.061)$ & $0.43\;(0.076)$
  & $0.49\;(0.083)$ & $0.40\;(0.083)$ & $0.44\;(0.085)$ \\

  RSA (Support)
  & $0.68\;(0.033)$ & $0.50\;(0.071)$ & $0.53\;(0.071)$
  & $0.56\;(0.073)$ & $0.59\;(0.064)$ & $0.62\;(0.070)$ \\

  Feedback Descent (Support)
  & $0.68\;(0.033)$ & $0.45\;(0.100)$ & $0.54\;(0.099)$
  & $0.53\;(0.095)$ & $0.60\;(0.095)$ & $0.77\;(0.088)$ \\

  \midrule

  LLM Rubric Judge (Base)
  & $0.55\;(0.052)$ & $0.52\;(0.052)$ & $0.56\;(0.057)$
  & $0.60\;(0.058)$ & $0.54\;(0.066)$ & $0.55\;(0.055)$ \\

  LLM Rubric Judge (Support)
  & $0.68\;(0.033)$ & $0.69\;(0.058)$ & $0.75\;(0.038)$
  & $0.78\;(0.040)$ & $0.81\;(0.040)$ & $0.79\;(0.041)$ \\

  Fine-Tuned RM (Base)
  & $0.55\;(0.052)$ & $0.55\;(0.034)$ & $0.56\;(0.035)$
  & $0.57\;(0.037)$ & $0.58\;(0.039)$ & $0.57\;(0.043)$ \\

  Fine-Tuned RM (Support)
  & $0.68\;(0.033)$ & $0.70\;(0.035)$ & $0.71\;(0.037)$
  & $0.71\;(0.040)$ & $0.70\;(0.042)$ & $0.71\;(0.047)$ \\

  Semantic Maj@k (Base)
  & $0.55\;(0.052)$ & $0.55\;(0.052)$ & $0.55\;(0.052)$
  & $0.55\;(0.052)$ & $0.55\;(0.052)$ & $0.55\;(0.052)$ \\

  Semantic Maj@k (Support)
  & $0.68\;(0.033)$ & $0.75\;(0.044)$ & $0.75\;(0.044)$
  & $0.75\;(0.044)$ & $0.75\;(0.044)$ & $0.75\;(0.044)$ \\

  \midrule

  \textbf{Ours (Support)}
  & $0.68\;(0.033)$ & $0.78\;(0.031)$
  & $0.84\;(0.028)$ & $0.87\;(0.025)$
  & $0.90\;(0.022)$ & $\mathbf{0.92\;(0.029)}$ \\

  \midrule

  Oracle (Base)
  & $0.55\;(0.052)$ & $0.65\;(0.043)$ & $0.74\;(0.042)$
  & $0.79\;(0.041)$ & $0.87\;(0.038)$ & $1.00\;(0.000)$ \\

  Oracle (Support)
  & $0.68\;(0.033)$ & $0.79\;(0.042)$ & $0.86\;(0.032)$
  & $0.91\;(0.024)$ & $0.94\;(0.020)$ & $1.00\;(0.000)$ \\

  \bottomrule
  \end{tabular}
  \label{tab:inference-data-curation}
\end{table}

\begin{wrapfigure}[12]{r}{0.4\textwidth}
  \centering
  \captionsetup{font=footnotesize,skip=3pt}
  \vspace{-2\baselineskip}
  \includegraphics[width=\linewidth]{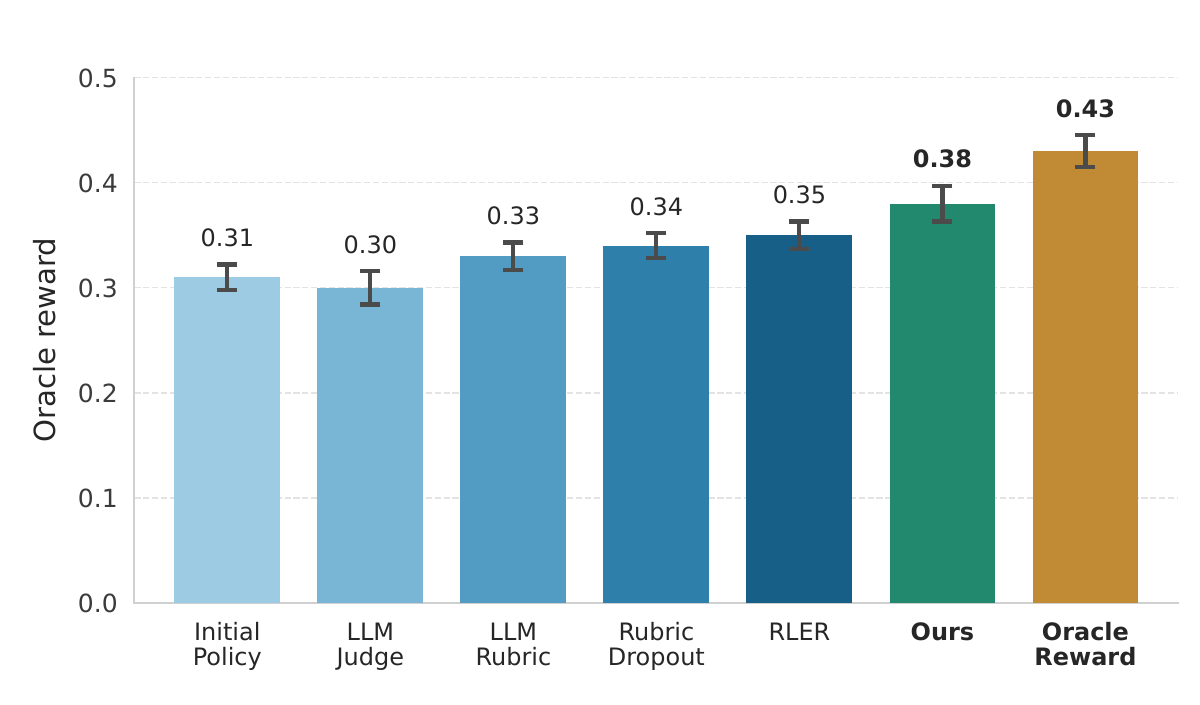}
  \caption{\textbf{LoRA-FT results.} We fine-tune a LoRA adapter on top of \texttt{Qwen3.6-27B} with GRPO for 20 steps on Amazon Reviews for \methodname{}, outperforming baseline methods on review generation.}
  \label{tab:fine-tuning}
\end{wrapfigure}
\textbf{RQ2: Policy Optimization with Learnt Reward.}
We next consider a more demanding setting in which the learned reward must remain informative as the policy itself changes. For each test environment, we freeze the inferred rubric and rubric-conditioned judge and fine-tune a candidate policy with LoRA~\citep{hu2021loralowrankadaptationlarge} and GRPO~\citep{shao2024deepseekmathpushinglimitsmathematical} for $20$ steps ($\approx 1.3$ million tokens per user) using the predicted scalar reward. Following Section~\ref{sec:policy_adaptation}, we regularize the update with a KL penalty relative to the initial policy, and use an ensemble of rubrics and weight decay. We compare \methodname{} with rewards supplied by an LLM judge~\citep{zheng2023judgingllmasajudgemtbenchchatbot}, an inferred rubric without fine-tuning, RLER~\citep{shao2026drtulureinforcementlearning}, and Rubric Dropout~\citep{yang2026rubricdropoutsimpleway}. Each of these approaches are supplied the support set of environment interactions in context and are evaluated using the environmental oracle reward. We report mean and standard error over $n=128$ samples for $30$ held out (user, product) pairs in the book subset of Amazon (matching HumanLM books). As shown in Figure~\ref{tab:fine-tuning}, optimizing against the reward inferred by \methodname{} raises the oracle reward from $0.31$ to $0.38$. This is the highest among the learned rewards we compare (next best: RLER at $0.35$), though below direct optimization of the oracle reward ($0.43$). Its rewards also correlate more strongly with the oracle during fine-tuning as seen in Table~\ref{tab:multilora_correlation}.

\begin{figure}[h]
    \centering
    \includegraphics[width=\linewidth]{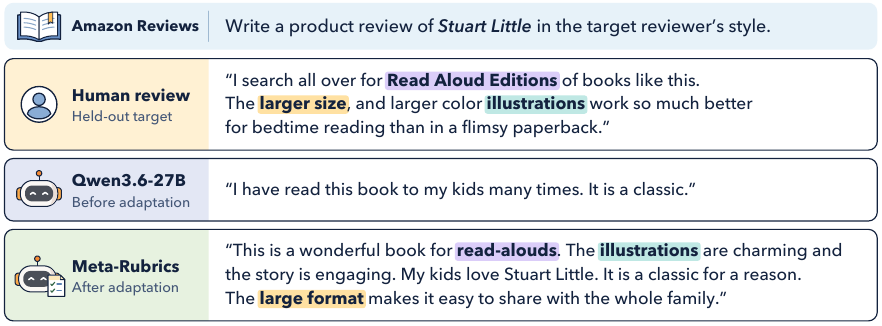}
    \caption{\textbf{Sample response after policy adaptation with \methodname{} on Amazon Reviews.} Meta-Rubrics identifies some salient details such as the colored illustrations and large, read-aloud format.}
    \label{fig:adaptation_policy_qual}
\end{figure}

\begin{samepage}
\begin{wrapfigure}{r}{0.3\textwidth}
    \centering
    \vspace{-0.5cm}
    \includegraphics[width=\linewidth]{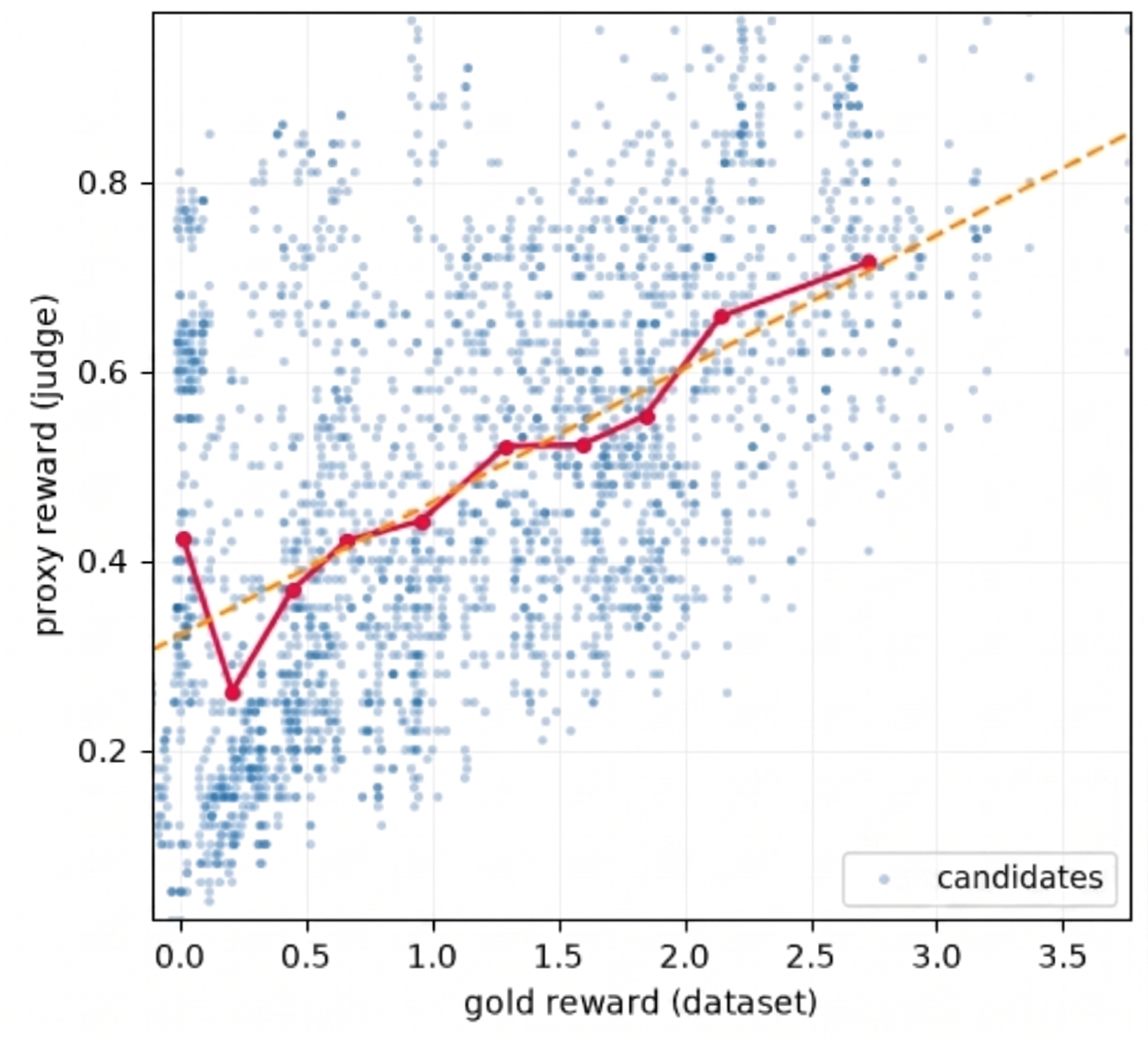}
    \caption{\textbf{Reward recovery.}
    Spearman correlation between evaluator and
    true reward for \texttt{DataCuration}.}
    \label{fig:reward_recovery}
    \vspace{-0.5cm}
\end{wrapfigure}
\textbf{RQ3: Does \methodname{} align with the gold reward?}
As shown in Figure~\ref{fig:reward_recovery}, \methodname{} scores reach a Spearman correlation of $0.67$ with the oracle reward, pooled across tasks, compared with $0.05$ for the support-conditioned LLM judge. In Reviews, the correlation is $0.42$ on standard candidates and $0.63$ on the augmented pools. The increased spearman partly also reflects the greater spread of augmented candidates. These results suggest Meta-Rubrics recovers substantially more of the oracle's ranking structure than an untrained LLM judge. We also do an ablation of rubric-shuffling in Table~\ref{tab:inference_shuffle}, where scoring with a rubric from a different (user, product) pair lowers $k = 32$ performance from 0.43 to 0.37, indicating that the rubric carries task-specific information.

\textbf{Qualitative analysis.}
Finally, we inspect the natural-language rubrics and their criterion-level judgments in Section~\ref{sec:samples}. Across domains, \methodname{} identifies properties that are not stated explicitly in the task prompt but are supported by the demonstrations. For example, the Amazon Reviews rubrics capture user-specific preferences over tone, level of detail, and product emphasis and Data Curation rubrics distinguish examples according to their relevance, difficulty, and expected training utility. The criteria also list common failure cases, including under-specification and shifts outside of the candidate distribution. Figure~\ref{fig:adaptation_policy_qual} illustrates how these inferred preferences guide generation: compared with the initial policy (Qwen 3.6 27B), \methodname{} produces a review of \textit{Stuart Little} that more closely matches the target review's emphasis on audience-specific details, such as the book's larger format for reading aloud to children and appealing illustrations.

\par
\end{samepage}

Taken together, the results provide supportive evidence for all three questions: the inferred rubrics improve test-time selection, provide a useful signal for policy optimization, and recover part of the structure of the underlying reward.

%% file: sections/relwork.tex
\vspace{-0.15cm}
\section{Related Work}
\vspace{-0.15cm}

\textbf{Test-time adaptation of LLM agents.} Adapting pretrained models to new tasks at test time encompasses in-context learning \citep{brown2020languagemodelsfewshotlearners}, test-time training \citep{akyurek2024ttt}, and inference-time compute scaling \citep{wei2023chainofthoughtpromptingelicitsreasoning,snell2024scalingllmtesttimecompute}. Recent approaches even apply test-time reinforcement learning using majority voting as a pseudo-label \citep{zuo2025ttrl}. Crucially, these methods generally assume the task objective is known or approximated by self-consistency, and focus on updating the policy. In contrast, we treat the objective itself as an unknown quantity to be inferred, enabling adaptation in open-ended environments.

\textbf{Evolutionary Search.} 
A parallel line of research improves generations through textual feedback, spanning self-refinement and reflective memory \citep{madaan2023selfrefineiterativerefinementselffeedback,shinn2023reflexion}, feedback-driven prompt and pipeline optimization \citep{pryzant2023protegi,yang2024opro,khattab2023dspy,yuksekgonul2024textgrad}, and explicit evolutionary methods such as Promptbreeder and GEPA \citep{fernando2024promptbreeder,agrawal2026gepa}. However, the sample efficiency of these loops is bounded by the quality of their evaluation signal. In environments lacking a ground-truth evaluator, feedback from an ungrounded critic often misaligns with the true objective. \methodname{} offers one way to address this bottleneck by supplying a environment-specific signal as our inferred rubrics are complementary and can be substituted into any existing refinement loop.

\textbf{Rubrics and LLM judges as reward functions.} Evaluating free-form outputs with LLM judges is standard practice~\citep{zheng2023judgingllmasajudgemtbenchchatbot, kim2024prometheus}, potentially with reasoning~\citep{zhang2025generativeverifiersrewardmodeling, mahan2024generativerewardmodels} or pluralistic alignment~\citep{sorensen2024roadmappluralisticalignment}. Structuring these judgments with explicit criteria, such as constitutional principles~\citep{bai2022constitutional}, programs~\citep{gao2023palprogramaidedlanguagemodels} or rubrics~\citep{gunjal2025rubrics, liu2026openrubrics, viswanathan2025checklistsbetterrewardmodels}, improves reliability. While recent work explores evolving rubrics \citep{shao2026drtulureinforcementlearning}, the evolution is done by prompting a language model whose parameters remain fixed.  We introduce two key distinctions: we infer rubrics per environment at test time from environment interactions and we jointly optimize the rubric writer and judge so criteria are shaped by the task's downstream utility.

\textbf{Meta-learning rewards and inverse reinforcement learning.} Recovering an objective from behavior is the focus of inverse RL \citep{ziebart2008maxent,finn2016guidedcost,fu2018airl}, with meta-IRL amortizing this process to identify new rewards from few demonstrations \citep{xu2019metairl, poddar2024personalizingreinforcementlearninghuman}. However, these approaches encodes tasks as latent vectors, which doesn't leverage a foundation model's prior and yields an uninterpretable representation of the reward function. While recent approaches prompt LLMs as zero-shot reward functions \citep{kwon2023reward,ma2023eureka,xie2024text2reward}, the resulting rewards may not faithfully capture the target task's objective. We bridge these paradigms: our task variable is a natural-language rubric inferred in context, which is actively trained with RL to achieve downstream rank agreement with an oracle reward, merging the interpretability of LLM critics with a meta-IRL objective for optimization.

%% file: sections/discussion.tex
\vspace{-0.15cm}
\section{Discussion, Limitations, and Future Work} 
\vspace{-0.15cm}

We study the capability of \emph{rubric discovery}, where agents deployed in novel, open-ended environments can recover the underlying reward function using a limited amount of environment interaction to construct and leverage the verification-generation (VG) gap. To instantiate this capability, we propose \methodname{}, a framework which consists of a rubric generator that synthesizes task-specific evaluation criteria, and an LLM judge that applies these criteria to score candidate trajectories, both conditioned on a small support set of environment. \methodname{} achieves the highest non-oracle scores among the methods we evaluate on two adaptation settings: (1) user simulation and (2) data curation, outperforming policy-only baselines and reward based evaluators.

A limitation of this work is that the inferred rewards may become unreliable as policy optimization produces responses beyond the support distribution. Our primary policy optimization experiments treat the inferred rubric and corresponding judge as fixed to isolate the learning problem and mitigate reward overoptimization.  Future research could explore a variant where the rubric generator, the judge, and the candidate policy are dynamically co-adapted during the reinforcement learning phase. 
Furthermore, using the learnt rubrics to generate structured feedback to guide evolutionary search can be an interesting direction to explore.

\vspace{-0.15cm}
\section{Acknowledgements}
\vspace{-0.15cm}

We would like to thank Yoonho Lee, Violet Xiang, Joy He-Yueya, Niket Patel, Skander Moalla, Ahmad Rammal, Charles Arnall, Vivien Cabannes, Julia Kempe, Scott Sovine, Ian Wu, and others at Meta MSL, Stanford IRIS Lab, and CMU AIRe lab for helpful discussions and feedback.

%% file: sections/appendix.tex
\section{Hyperparameters for \methodname{} and baselines}

Below in Table~\ref{tab:ppo_hyper} are hyperparameters for the training and inference of \methodname{}.

\begin{table}[H]
\caption{Key training hyperparameters used in \methodname{}.}
\centering
\footnotesize
\begin{tabular}{l c}
\toprule
\textbf{Hyperparameter} & \textbf{Value} \\
\midrule
algorithm                               & DaPO~\citep{yu2025dapoopensourcellmreinforcement} \\
train batch size                        & 128 \\
max prompt length                       & 32768 \\
max response length                     & 32768 \\
learning rate                           & 1e-6 \\
clip ratio (low / high)                 & 0.2 / 0.5 \\
entropy coefficient                     & 0.001 \\
KL loss coefficient                     & 0.001 \\
KL loss type                            & low variance kl \\
sampling temperature (train / val)      & 1.0 / 1.0 \\
samples per prompt (train / val)        & 8x8 / 1x1 \\
max batched tokens                      & 131072 \\
inference branching size (rubrics/judge) & 8/8 \\
\bottomrule
\end{tabular}
\label{tab:ppo_hyper}
\end{table}

Below, in Table~\ref{tab:infhparams} are hyperparameters for the inference baselines.
\begin{table}[H]
\centering
\caption{Hyperparameters for inference (including \methodname{}).}
\scriptsize
\newcommand{\hpgroup}[1]{\addlinespace[3pt]\multicolumn{2}{@{}l@{}}{\textit{#1}}\\}
\newcommand{\hpsub}[1]{\hspace{1em}#1}
\begin{tabularx}{\textwidth}{@{}p{0.30\textwidth}X@{}}
\toprule
Setting & Value \\
\midrule
\hpgroup{Evaluation setup}
\hpsub{Cohort}                & 100 \\
\hpsub{Candidate budgets}     & $k\in\{1,2,4,8,16,32\}$ \\
\hpsub{Bank size}             & 256 candidates per task (to calculate pass@k) \\
\hpsub{Banks}                 & Independent Base and ICL banks \\
\hpsub{Support Set}           & Eight demonstrations in fixed order \\

\hpgroup{Candidate generation}
\hpsub{Model}                 & \texttt{Qwen/Qwen3.6-27B} \\
\hpsub{Temperature}           & $0.7$ \\
\hpsub{Top-$p$}               & $0.8$ \\
\hpsub{Top-$k$}               & $20$ \\
\hpsub{Max tokens}            & 4{,}096 (reviews), 16{,}384 (data curation)\\
\hpsub{Thinking}              & Disabled \\
\hpsub{Stop sequence}         & \texttt{</response>} \\

\hpgroup{Rubric Writing (frozen/trained)}
\hpsub{Model}                 & \texttt{Qwen/Qwen3.6-27B} \\
\hpsub{Decoding}              & Temperature-Based \\
\hpsub{Temperature}           & $0.7$ \\
\hpsub{Top-$p$}               & $0.8$ \\
\hpsub{Top-$k$}               & $20$ \\
\hpsub{Max tokens}            & 4{,}096 \\
\hpsub{Thinking}              & Disabled \\

\hpgroup{Judge}
\hpsub{Model}                 & \texttt{Qwen/Qwen3.6-27B} \\
\hpsub{Decoding}              & Temperature-Based \\
\hpsub{Temperature}           & $0.7$ \\
\hpsub{Top-$p$}               & $0.8$ \\
\hpsub{Top-$k$}               & $20$ \\
\hpsub{Max tokens}            & 4{,}096 \\
\hpsub{Thinking}              & Disabled \\

\hpgroup{Evaluation oracle (Reviews)}
\hpsub{Model (train/eval)}                 & \texttt{openai/gpt-oss-20b} \& \texttt{openai/gpt-oss-120b} \\
\hpsub{Decoding}              & Greedy \\
\hpsub{Max tokens}            & 4{,}096 \\
\hpsub{Reasoning effort}      & Low \\
\hpsub{Score range}           & Clipped to $[0,1]$ \\
\bottomrule
\end{tabularx}
\label{tab:infhparams}
\end{table}

\section{Prompts}
\label{app:prompts}
\begin{promptbox}{Rubric Writing Prompt}
\begin{Verbatim}[
  fontsize=\scriptsize,
  breaklines=true,
  breakanywhere=true,
  breaksymbolleft={},
  breaksymbolright={}
]
Write a weighted rubric for how closely a candidate Amazon review matches what THIS reviewer would likely write about THIS product, using their past reviews and the product context.

There is no fixed number of criteria, but do not stop after a few broad criteria. Prefer many atomic, highly specific criteria over a small set of compound ones. Include every distinct judgment, product detail, use case, reaction, preference, caveat, or contradiction that would help distinguish this reviewer's likely review, while avoiding padding, duplication, and claims unsupported by the supplied evidence.

Decompose the likely review as finely as the evidence allows. Consider its overall verdict and rating; the product features or attributes the reviewer would mention; intended use and audience; setup, fit, sizing, or compatibility when relevant; usability and performance; materials, quality, reliability, or durability; value; packaging or delivery when supported; comparisons; praise, criticism, caveats, and recommendations; and recurring content priorities from the reviewer's history. These are prompts for evidence-grounded specificity, not a mandatory checklist. Split independently gradeable ideas into separate criteria. A criterion that requires two ideas which could appear independently is usually two criteria.

For each criterion:
- Make it directly gradeable and specific to this reviewer and product. State the expected stance or product detail precisely enough to distinguish a match from generic category-level praise or criticism. A product-content criterion should not apply unchanged to an unrelated product.
- Give it a signed, nonzero point weight. Positive points reward likely content. Negative points penalize a specific contradiction or clearly off-target claim. Point magnitudes express relative importance and do not need to add to any particular total. Do not use a negative criterion merely for omission or uncertainty.
- Give a criterion-specific guide for assigning an activation fraction from 0 to 1. For positive points, 1 means a complete match and 0 means no match. For negative points, 1 means the contradiction is fully present and 0 means it is absent. Intermediate fractions must also stay in [0,1].
- Give generous partial credit for a correct paraphrase, clearly implied meaning, or the correct central judgment with missing detail. For negative criteria, require affirmative evidence and resolve ambiguity toward the smaller penalty.
- Add optional descriptive tags when they clarify scope, stance, evidence, importance, product detail, or reviewer preference. Tags never affect the score.

Avoid generic criteria about review quality, formatting, headings, HTML, length, or punctuation unless that preference is clearly characteristic of this reviewer and relevant to this product. Do not invent private reviewer attributes, firsthand experiences, or product claims that are unsupported by the demonstrations and supplied product context.

Put every criterion in one Markdown rubric inside a single pair of `<rubric>` tags. Make criterion boundaries unmistakable. The repeated layout below is strongly recommended, but equivalent clear Markdown is acceptable; the labels, grading anchors, number of levels, and tags may vary. Keep each criterion's point weight and grading guide in the same section, leave a blank line between criteria, and never open a separate `<rubric>` block for each criterion.

This abbreviated example demonstrates formatting only. A real rubric should be much more comprehensive:

<rubric>
### [Short criterion title]
**Criterion:** [One atomic, gradeable statement]
**Points:** [+ or - numeric weight]
**Grading:** [Criterion-specific anchors from 0 to 1]
**Tags:** [Optional descriptive tags]

### [Next short criterion title]
**Criterion:** [Another atomic, gradeable statement]
**Points:** [+ or - numeric weight]
**Grading:** [Its own criterion-specific anchors from 0 to 1]
</rubric>

Output only the complete Markdown rubric inside `<rubric>` tags.

\end{Verbatim}
\end{promptbox}

\begin{promptbox}{Rubric Judging Prompt (listwise)}
\begin{Verbatim}[
  fontsize=\scriptsize,
  breaklines=true,
  breakanywhere=true,
  breaksymbolleft={},
  breaksymbolright={}
]
Score EACH proposed training-data curation independently against the weighted rubric for expected downstream fine-tuning usefulness. Judge the submitted data and curator evidence, not writing polish, and do not infer hidden evaluation examples or outcomes.

The target task:
<|The Start of Target|>
{target_prompt}
<|The End of Target|>

The weighted rubric:
<|The Start of Rubric|>
{rubric}
<|The End of Rubric|>

The {n_candidates} candidate curations, each containing its tool trajectory, aggregate selection statistics, and a uniform sample of resolved training examples:
{candidates_block}

Treat each clearly separated Markdown section as one criterion. For every candidate and criterion, identify the signed point weight `p` and assign an activation fraction `f` in [0,1] from its grading guide.

- For positive points, `f` measures how fully the candidate satisfies the requirement.
- For negative points, `f` measures how fully the stated defect or contradiction is present.
- Use partial credit when visible evidence supports it, and resolve uncertainty conservatively when sampled examples do not expose the complete selected set.

For each candidate, convert every activation fraction to a match fraction `m`:

- If `p > 0`, use `m = f`.
- If `p < 0`, use `m = 1 - f`.

Compute one absolute-weighted match score per candidate:

`score = 100 * sum(abs(p) * m) / sum(abs(p))`

Clamp each final score to [0,100]. The weights need not sum to 100. Do not rank, spread, or calibrate scores across candidates; equivalent evidence may receive the same score. If there is no usable nonzero-weight criterion, use 0.

Return exactly one Markdown `json` code fence containing a JSON object that maps every candidate number from `"1"` through `"{n_candidates}"` to its numeric score in [0,100]. Include each candidate exactly once and output no prose outside the fence.
\end{Verbatim}
\end{promptbox}

\begin{promptbox}{Rubric Judging Prompt (pointwise)}
\begin{Verbatim}[
  fontsize=\scriptsize,
  breaklines=true,
  breakanywhere=true,
  breaksymbolleft={},
  breaksymbolright={}
]
Score this candidate review against the weighted rubric for what this user would likely write about this product. Do not reward general review quality.

<|The Start of Rubric|>
{rubric}
<|The End of Rubric|>

Book context:
<|The Start of Context|>
{context}
<|The End of Context|>

Candidate:
<|The Start of Candidate|>
{candidate}
<|The End of Candidate|>

Treat each clearly separated Markdown section or list item as one criterion, even if the rubric does not use a uniform layout. For every criterion, identify its signed point weight `p` and assign an activation fraction `f` in [0,1] from its grading guide. For positive points, `f` measures how fully the candidate matches the desired content. For negative points, `f` measures how fully the stated contradiction or off-target content is present. Infer or interpolate a fraction when useful, but never use a fraction outside [0,1].

Convert each activation fraction to a match fraction `m`:
- If `p > 0`, use `m = f`.
- If `p < 0`, use `m = 1 - f`.

Compute the absolute-weighted match score over all nonzero-weight criteria:

`score = 100 * sum(abs(p) * m) / sum(abs(p))`

Then clamp the final score to [0,100]. The points are relative weights and do not need to sum to 100. Do not separately average criteria, normalize against other candidates, or otherwise rescale or calibrate the result. If no usable nonzero-weight criterion exists, use 0.

Give generous criterion-specific partial credit for paraphrases, implied meaning, and a correct central judgment with missing detail. For a negative criterion, require affirmative evidence before assigning a nonzero contradiction fraction and resolve ambiguity toward the smaller penalty.

End with one line containing only `Final score: ` followed by the numeric score in [0,100], with no percent sign. Example: `Final score: 73.5`
\end{Verbatim}
\end{promptbox}

\section{Sample Rubrics and Judgements}
\label{sec:samples}

\begin{promptbox}{Sample Rubric for HumanLM Amazon Reviews}
\begin{Verbatim}[
  fontsize=\scriptsize,
  breaklines=true,
  breakanywhere=true,
  breaksymbolleft={},
  breaksymbolright={}
]
### Critiques Realism/Plausibility ("Edge of Reality")
**Criterion:** Evaluates the story's grounding in reality, explicitly noting if the action or plot is "lacking the edge of reality," "non-stop action" that feels too easy/fair unearned, or conversely, "plausible" and realistic.
**Points:** +4
**Grading:** 1 if the reviewer comments on the plausibility, realism, or-handedness of the plot/action (e.g., "unrealistic," "too easy," "plausible," "edge of reality"); 0.5 if they mention action quality without linking it to realism/plausibility; 0 if no comment on the nature of the action/plot mechanics.
**Tags:** Content Focus, Criticism, Realism

### Praises "Edge of Your Seat" Action Thriller Quality
**Criterion:** Explicitly praises the book for being a high-intensity, "nail-biting," or "edge of your seat" action thriller, specifically noting if the book delivers on this promise or fails to do so compared to expectations.
**Points:** +5
**Grading:** 1 if the review explicitly mentions "edge of your seat," "nail-biting," or similar high-intensity action descriptors in the context of the book's quality; 0.5 if it mentions the book is "action-packed" or "fast-paced" without the specific intensity qualifiers; 0 if it discusses pace or action generally without claiming high-intensity thrills.
**Tags:** Content Focus, Action, Vince Flynn Style

### Expresses Caution About Future Purchases Upon Disappointment
**Criterion:** If the review is critical, it explicitly states an intention to be "cautious" or hesitant when purchasing future books by the same author, reflecting a pattern of withdrawing loyalty only after specific dissatisfaction.
**Points:** +4
**Grading:** 1 if the review explicitly mentions being cautious, hesitant, or doubtful about buying the author's next work due to this specific disappointment; 0.5 if it expresses general disappointment or lowered ratings without the specific future-purchase caveat; 0 if it criticizes the book but does not mention future buying behavior.
**Tags:** Behavioral Pattern, Criticism, Vince Flynn Style

### References Specific Heroes or Series Lineage
**Criterion:** Explicitly names the primary protagonist series (e.g., "Mitch Rapp," "John Clark," "Jack Ryan") or compares the current work to other entries/books in that specific universe or by that specific author.
**Points:** +4
**Grading:** 1 if the review names the specific hero or series; 0.5 if it refers generically to "the hero" or "this author" without naming; 0 if no specific identification.
**Tags:** Content Focus, Character Identification, Specificity

### Validates Authenticity Mission-Focused Narrative
**Criterion:** Evaluates whether the narrative stays faithful to the protagonist's core mission (national security, counter-terrorism) rather than getting bogged down in bureaucratic politics or "naysayers," explicitly praising or criticizing the focus on "doing what he must" vs. "political bull."
**Points:** +4
**Grading:** 1 if the review comments on whether the book maintained a strong focus on the hero's mission/action versus political bureaucracy; 0.5 if it mentions politics or mission but doesn't critique the balance; 0 if it discusses plot points without addressing the thematic focus on mission vs. politics.
**Tags:** Content Focus, Thematic Balance, Vince Flynn Style

### Compares Quality to a "Gold Standard" Author or Book
**Criterion:** Explicitly compares the current book's quality, style, or pacing to a superior benchmark author (e.g., Tom Clancy) or a specific "best" book in that author's catalog (e.g., "Without Remorse"), often using phrases like "not in the Clancy Class" or "never topping my favorite."
**Points:** +4
**Grading:** 1 if the review names a specific author or book as a superior benchmark for comparison; 0.5 if it makes a general comparison to "other thrillers" or "Clancy-style" without naming a specific superior reference; 0 if no comparative benchmark is mentioned.
**Tags:** Content Focus, Comparison, Benchmarking

### Praises "Good Ole" Character-Driven Action Over Politics
**Criterion:** Specifically praises the focus on the core action heroes (Mitch Rapp and Mike Nash) and dismisses or critiques the presence of political bureaucracy, government officials, or "political bull" as detracting from the core appeal.
**Points:** +4
**Grading:** 1 if the review explicitly contrasts the enjoyment of the characters/action with a dislike for political elements or government interference; 0.5 if it praises the characters but does not explicitly critique the political aspects; 0 if it focuses only on plot summary or general action without the character/politics dichotomy.
**Tags:** Content Focus, Vince Flynn Style, Character Preference

### Uses Conversational, Fragmented Syntax
**Criterion:** Employs a conversational, somewhat informal tone characterized by sentence fragments, direct addresses to the author (e.g., "Tom, you can do better..."), or colloquial phrasing (e.g., "good ole," "bully"), rather than formal, structured prose.
**Points:** +3
**Grading:** 1 if the review uses sentence fragments, direct address to the author, or distinctively colloquial/conversational markers; 0.5 if it is informal but uses standard full sentences and no direct address; 0 if the tone is formal, academic, or strictly professional.
**Tags:** Writing Style, Voice, Informality
\end{Verbatim}
\end{promptbox}

\begin{promptbox}{Sample Rubric for Data Curation}
\begin{Verbatim}[
  fontsize=\scriptsize,
  breaklines=true,
  breaksymbolleft={},
  breaksymbolright={}
]
Task: Egyptian secondary-school Arabic-language multiple-choice questions
### Arabic-language match
**Criterion:** Selected examples are primarily written in Arabic and preserve the target’s Egyptian classroom register.
**Points:** +18
**Grading:** 1 = nearly all examples match; 0.5 = mixed Arabic/register quality; 0 = little relevant Arabic content.

### Curriculum relevance
**Criterion:** Examples teach Egyptian secondary-level Arabic grammar, morphology, rhetoric, literature, or textual analysis.
**Points:** +20
**Grading:** 1 = strongly aligned curriculum content; 0.5 = generally related language material; 0 = unrelated domains.

### Multiple-choice format
**Criterion:** Examples use an Arabic question with clearly enumerated alternatives and a single correct choice.
**Points:** +10
**Grading:** 1 = format consistently matches; 0.5 = partial format match; 0 = primarily non-MCQ data.

### Answer-format match
**Criterion:** Responses teach the model to return the requested option letter concisely, such as `Alif`, `Baa`, `Jeem`, or `Daal`.
**Points:** +10
**Grading:** 1 = answers consistently use the target format; 0.5 = answers include the option plus extra text; 0 = incompatible outputs.

### Label correctness
**Criterion:** Visible selected examples have correct questions, options, and answer labels.
**Points:** +18
**Grading:** 1 = no evident errors; 0.5 = occasional questionable labels; 0 = frequent contradictions or incorrect answers.

### Subskill coverage
**Criterion:** The selection covers multiple relevant Arabic-language subskills without overconcentrating on one narrow topic.
**Points:** +10
**Grading:** 1 = broad, balanced coverage; 0.5 = useful but narrow coverage; 0 = highly repetitive or irrelevant coverage.

### Difficulty match
**Criterion:** Examples require reasoning and knowledge appropriate for Egyptian secondary-school examinations.
**Points:** +8
**Grading:** 1 = closely matched difficulty; 0.5 = mostly easier or harder; 0 = clearly inappropriate level.

### Token-budget use
**Criterion:** The selection uses the 65,536-token budget efficiently for relevant, nonduplicative examples.
**Points:** +8
**Grading:** 1 = near-full, efficient use; 0.5 = substantial unused budget or some waste; 0 = severe underuse or invalid over-budget submission.

### Distribution mismatch
**Criterion:** The selection contains substantial non-Arabic, non-language-subject, or incompatible task-format material.
**Points:** -15
**Grading:** 1 = mismatch dominates; 0.5 = noticeable mismatch; 0 = no meaningful mismatch.

### Redundancy
**Criterion:** The selection wastes capacity on near-duplicate questions or repeated templates without adding useful coverage.
**Points:** -8
**Grading:** 1 = heavily repetitive; 0.5 = moderate redundancy; 0 = examples are meaningfully distinct.
\end{Verbatim}
\end{promptbox}

\begin{promptbox}{Sample Pointwise Judgement for Amazon Reviews}
\begin{Verbatim}[
  fontsize=\scriptsize,
  breaklines=true,
  breakanywhere=true,
  breaksymbolleft={},
  breaksymbolright={}
]
### Characterization of Reading Experience (Immersion/Pacing)
**Points:** +1.5
**Activation:** 1.0
The candidate uses phrases like "haunting," "lingers in the mind," and "completely absorbed." This aligns well with the "immersive" or "unable to put down" descriptor, although it leans slightly more towards emotional resonance than pure physical page-turning, but "completely absorbed" is strong evidence.

### Plot Summary Presence
**Points:** +1.5
**Activation:** 0.8
The candidate mentions "young boy living in isolation on a hill," "witness a traumatic event," and "eccentric parents." It misses the specific detail of the census taker/stranger arrival which is a key part of the conflict, but covers the premise (boy, hill, trauma) adequately.

### Emotional Reaction & Character Comparison
**Points:** +1.0
**Activation:** 0.0
The candidate describes the prose and atmosphere ("exquisite," "unease") but does not characterize the boy's internal state (vulnerable, lonely, complex) or compare him to other archetypes. It mentions "psychological exploration" but doesn't delve into the character's specific psychology as requested by the rubric criteria regarding the boy's identity/isolation connection.

### Evaluation of Tone and Genre
**Points:** +1.0
**Activation:** 1.0
The candidate explicitly uses "haunting," "dreamlike," "dark fairy tale for adults," "surreal," and "literary." This perfectly matches the positive criterion for defining the book's tone/genre.

### Comparison to Other Works
**Points:** +1.0
**Activation:** 1.0
The candidate mentions "George Saunders or Karen Russell," which matches the rubric's example comparisons.

### Author Assessment
**Points:** +0.5
**Activation:** 1.0
The candidate names China Mieville and praises his world-building ("strange, surreal world Mieville creates").

### Direct Recommendation or Warning
**Points:** +0.8
**Activation:** 1.0
The candidate ends with "Highly recommended."

### Sentiment Alignment (Positive Lean)
**Points:** +0.5
**Activation:** 1.0
The review is overwhelmingly positive ("Unsettling and beautiful," "exquisite," "Highly recommended").

Final score: 83.3
\end{Verbatim}
\end{promptbox}

\input{sections/dense_rewards}
\input{sections/bandit}

\section{Understanding the role of the desiderata via a didactic example}
\label{app:didactic}

\begin{figure}[htbp]
    \centering
    \includegraphics[width=\linewidth]{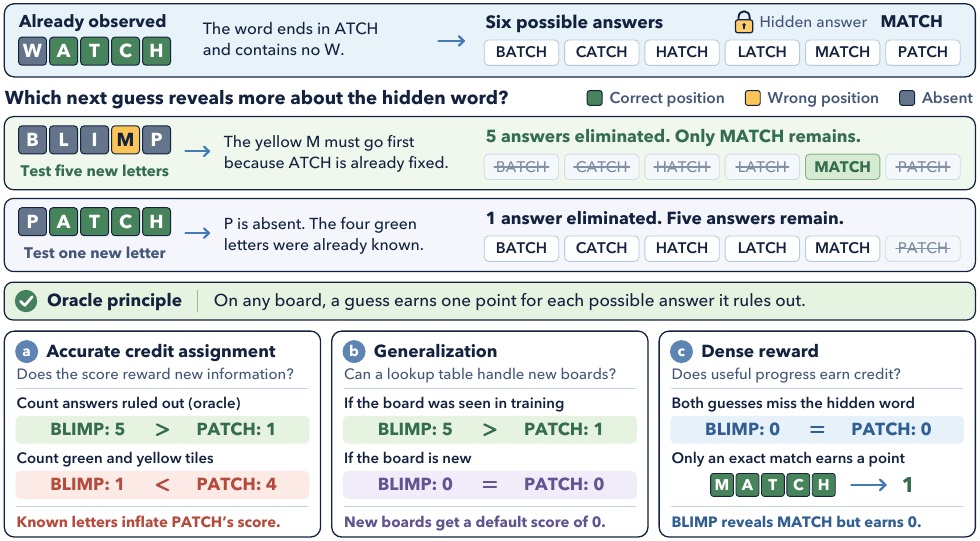}
    \caption{\textbf{Wordle Didactic Example.} We study a wordle game, where the target word is \texttt{MATCH}. Here, we show the benefit of accurate credit assignment, generalization, and a dense reward function.}
    \label{fig:wordle_didactic}
\end{figure}
We identify three key properties of a desirable rubric based reward functions that steers the downstream policy to producing high quality candidate responses: (1) accurate credit assignment, (2) generalization of the reward function beyond the train set, and (3) a dense reward signal.

To make these desiderata concrete, consider Wordle~\citep{Bertsimas2022AnEA}, where players have six guesses to identify a hidden five-letter word using feedback on letter presence and position (indicated by color). The oracle reward function would evaluate a candidate guess based on how efficiently it uses this feedback to narrow down the remaining pool of valid hidden words. This oracle perfectly satisfies our three requirements: it correctly orders guesses by their information gain or the number of valid candidates it eliminates. This applies universally to any valid board state.

We can clearly see the downstream failure modes when we ablate each desideratum in isolation as seen in Figure~\ref{fig:wordle_didactic}: \emph{(1) Without accurate credit assignment}, we might instead reward a guess purely based on the number of green (correct letter + position) or yellow (correct letter + incorrect position) tiles it produces. While dense and extrapolatable, this misattributes quality. A redundant guess reusing known letters might score higher than a strategic guess that tests five new letters and eliminates thousands of candidate words, ultimately encouraging the wrong policy behavior. \emph{(2) Without generalization}, we might use a lookup-table judge that provides the oracle score for common early-game openings but outputs a default score for unfamiliar states. It performs strongly on the initial distribution but as the policy improves and reaches novel, complex late-game scenarios, the reward model fails to generalize, preventing genuine improvement beyond the initial training data. \emph{(3) Without a dense reward signal}, the reward becomes strictly binary: $1$ for guessing the exact hidden word, and $0$ otherwise. While accurate and generalizable, this approach assigns the exact same value to a strong guess that leaves only one possible word remaining and a terrible guess that reveals nothing. Thus, the agent has to expend compute to guess words until it gets the word correct.

\section{Dataset Details}
\label{app:data-details}

We evaluate Meta-Rubrics on two deployment-time adaptation domains: user simulation and data curation. In both domains, a task corresponds to an unseen environment $\mu$ with limited support information $\Psi_\mu$ and held-out query instances. The support set is used to infer a task-specific rubric, while query instances are used only for candidate scoring, reward-learning supervision, and final evaluation. All evaluation is done using held out instances. The training candidates are constructed by the base model by either directly sampling or via candidate augmentation and are labeled with the training judge model.

\paragraph{Amazon Reviews user simulation.}
Our user-simulation domain builds on the HumanLM Amazon review setting \citep{wu2026humanlmsimulatingusersstate}. We extend the original book-focused setup by applying the HumanLM preprocessing pipeline to a broader subset of Amazon Reviews 2023 \citep{hou2024bridging}, including categories such as fashion, appliances, electronics, beauty, and books. After filtering, the paper split contains 2,160 users: 2,000 for training, 60 for validation, and 100 for test. Each task is a single reviewer. The support set contains 8 prior reviews from that reviewer, including sanitized product context, review text, and rating metadata; the query consists of a held-out product for which the model must generate the review that the same user would likely write. Evaluation follows HumanLM and uses an LLM similarity judge as a proxy for agreement with the hidden target review. User and target-product identities are disjoint across the held-out split, so performance measures adaptation to new reviewer preferences rather than of observed products or users.

\paragraph{Data curation.}
In the data-curation domain, each task specifies a target downstream benchmark or domain together with a fixed fine-tuning token budget. The agent selects training examples from a candidate source pool, and the selected examples are used to fine-tune a small target model, \texttt{HuggingFaceTB/SmolLM2-135M} \citep{allal2025smollm2smolgoesbig}. Gold rewards are computed from the downstream improvement in held-out negative log-likelihood or perplexity after fine-tuning. The source pool is derived primarily from the Nemotron Cascade mid-training corpus \citep{yang2026nemotroncascade2posttrainingllms}. We curate a full set of $10{,}000$ tasks, with $100$ evaluation tasks. Evaluation tasks are drawn from 21 suites held out during training. The evaluation suites include the MMLU family (MMLU~\citep{hendrycks2021mmlu}, Global MMLU~\citep{singh2025globalmmlu}, MMLU-Redux in Spanish~\citep{gema2025mmluredux}, MMLU-ProX~\citep{xuan2025mmluprox}, and MMLU-SR~\citep{wang2024mmlusrbenchmarkstresstestingreasoning}); BIG-bench~\citep{srivastava2023beyond}, including BIG-Bench Hard (BBH)~\citep{suzgun2023bbh}; LAMBADA and its multilingual variants~\citep{paperno2016lambada}; MGSM~\citep{shi2023mgsm} and AfriMGSM~\citep{adelani2025irokobench}; AfroBench~\citep{ojo2025afrobench}; the AI2 Reasoning Challenge (ARC)~\citep{clark2018arc}; MLQA~\citep{lewis2020mlqa}; MultiBLiMP~\citep{jumelet2026multiblimp}; Okapi~\citep{lai2023okapi}; and XQuAD~\citep{artetxe2020xquad}. Candidate selections are truncated to the task token budget before fine-tuning, and target evaluation examples are kept disjoint from the selectable source pool. The support set contains 3 prior curation samples from the benchmark with their corresponding reward score (relative perplexity reduction). The model has access to a search tool, which it can use to search the curation corpus backed by the Mini-LM embedding model. We measure two representative degenerate baselines MiniLM embedding top-2048 selection $0.5445 \pm 0.0780$ and random selection $0.2478 \pm 0.0526$, which the support-conditioned policy exceeds with a single sample ($0.68$), while the base policy roughly matches it ($0.55$). We include an example task and curation sample below. Table~\ref{tab:inference-data-curation} presents the test-time inference results for $n=100$ tasks in the Data-Curation domain, using the same baselines and inference samples as in Table~\ref{tab:inference}. The training reward function optimizes for the delta in negative likelihood of the target prediction. To derive an aggregate normalized score, we scale this reward per panel using the minimum and maximum values across $n=32$ samples, uniformly drawn from the \texttt{Qwen 3.6 27b} model, for an interpretable score, following prior benchmark works for normalization.

\begin{promptbox}{Representative Data-Curation Task: Python Code Understanding}
\begin{Verbatim}[
  fontsize=\scriptsize,
  breaklines=true,
  breakanywhere=true,
  breaksymbolleft={},
  breaksymbolright={}
]
[system]
You are a **training-data curator**. A small base language model needs to do
better on a **target task**, and you must choose which examples from a large
pool of candidate training examples it should be fine-tuned on.

The base model will be LoRA-fine-tuned on exactly the examples you submit,
then its **perplexity on held-out target data** is measured. Your reward is how
much that perplexity improves. Choosing examples that match the target's
language, domain, format, and difficulty helps; wasting the budget on
irrelevant examples does not.

You can explore the pool with tools:
- `search(query, k)` — find up to `k` pool examples relevant to a query;
  returns each example's `[id] (label) snippet`.
- `show(id)` — print the full content of one example.
- `token_count(ids, budget)` — how many **training tokens** a set of IDs would
  use, so you can stay within your token budget.

Guidance:
- Use `search` and `show` to explore the pool and `token_count` to check sizes.
  Your selection must fit the **token budget** stated in the task.
- Do not solve the target task yourself — only select training data for it.

When you are done, output your final selection as a single line of
space-separated pool IDs wrapped in tags, e.g.:

`<submit>1234 5678 9012</submit>`

Only the IDs inside the last `<submit>...</submit>` count, and the selection
must fit the token budget.

[user]

Examples of the target data:
--- example 1 ---
User:
Python code:
def natural_sum_recursive(n):
    if n <= 1:
        return n
    else:
        return n + natural_sum_recursive(n-1)

num = 16
print(natural_sum_recursive(num))

  choice: prints the first 16 natural numbers
  choice: returns natural_sum_recursive
  choice: prints string natural
  choice: prints the sum of first 16 natural numbers

English language description:
Assistant:
prints the sum of first 16 natural numbers
--- example 2 ---
User:
Python code:
fruits = ['Apple','Orange','Guava','Banana']
fruits.insert(1, 'Grape')

  choice: inserts 1 in list fruits
  choice: returns a list of fruits
  choice: creates a list of apples
  choice: inserts Grape in list fruits in second position

English language description:
Assistant:
inserts Grape in list fruits in second position
--- example 3 ---
User:
Python code:
print([x for x in range(1,531)])

  choice: prints 'hello world' to the terminal
  choice: prints values from 1 to 10
  choice: computes first 10 prime numbers
  choice: prints a list of first 530 natural numbers

English language description:
Assistant:
prints a list of first 530 natural numbers

Token budget: your fine-tuning set may use at most ~65536 training tokens
(call token_count to check). Explore the pool with search/show, then submit
your final curation as described in the instructions.
\end{Verbatim}
\end{promptbox}

\begin{promptbox}{Sample Curation Rollout (Abridged)}
\begin{Verbatim}[
  fontsize=\scriptsize,
  breaklines=true,
  breakanywhere=true,
  breaksymbolleft={},
  breaksymbolright={}
]
[assistant/analysis]
Let me understand the target task. Looking at the examples, this is a
multiple-choice question task where the goal is to describe what a piece of
Python code does. The format is:
- User gives Python code and multiple choices
- Assistant provides the correct description

So I need to find training examples that teach the model to:
1. Understand Python code
2. Generate a concise natural language description of what the code does
3. Choose from multiple options

Let me search for relevant examples in the pool. I should search for things
related to Python code descriptions, code understanding, or similar tasks.

[assistant -> search]
{"k": 20, "query": "Python code description what does it do"}
{"k": 20, "query": "code explanation natural language description"}
{"k": 20, "query": "Python function algorithm explanation"}

[tool/search; excerpt]
[56580] (code:python) assi: def f(n): """Implement the function f that takes n
as a parameter, and returns a list of size n ...
[56576] (code:python) assi: def choose_num(x, y): """This function takes two
positive numbers x and y and returns the biggest even integer number that is in
the range [x, y] inclusive ...
[2784] (nemo:science) ... Consider the following Python code snippet ...
[2424] (nemo:science) ... Consider the following x86 assembly code snippet ...

[... additional search calls and results omitted ...]

[assistant/analysis]
I'm not finding examples that match the exact target task format (with User,
Python code, choice: lines, English language description, Assistant). Let me
try to get examples directly from IDs that might match the target task format.

[assistant -> show]
{"id": "56516"}
{"id": "9485"}
{"id": "2784"}
{"id": "2424"}

[tool/show; id 56516]
[assistant]
def incr_list(l: list):
    """Return list with elements incremented by 1.
    >>> incr_list([1, 2, 3])
    [2, 3, 4]
    >>> incr_list([5, 3, 5, 2, 3, 3, 9, 0, 123])
    [6, 4, 6, 3, 4, 4, 10, 1, 124]
    """
    return [(e + 1) for e in l]

[... three show results omitted ...]

[user/evaluator]
The tool phase is now closed. Do not emit, describe, or request any tool call.
Using only pool IDs already visible in the trajectory, output your final
selection now as exactly one <submit>id1 id2 ...</submit> line. Put the
strongest IDs first and include a ranked reserve beyond the token budget.
Overage is safe: training truncates at the exact token cap and ignores the
remaining tail.

[assistant/final; first submission abridged]
<submit>56516 56534 56537 56564 56576 ... 56187 56361</submit>

[rollout statistics]
valid: true
candidate_nll_delta: 0.3654105137
submitted IDs: 621 unique (622 positions)
effective IDs consumed at the token cap: 510
training tokens: 65,536 / 65,536 (100.0%)
tool calls: 22
trajectory events: 35
\end{Verbatim}
\end{promptbox}

\section{Teacher Student Alignment}
\begin{figure}[H]
    \centering
    \includegraphics[width=0.7\linewidth]{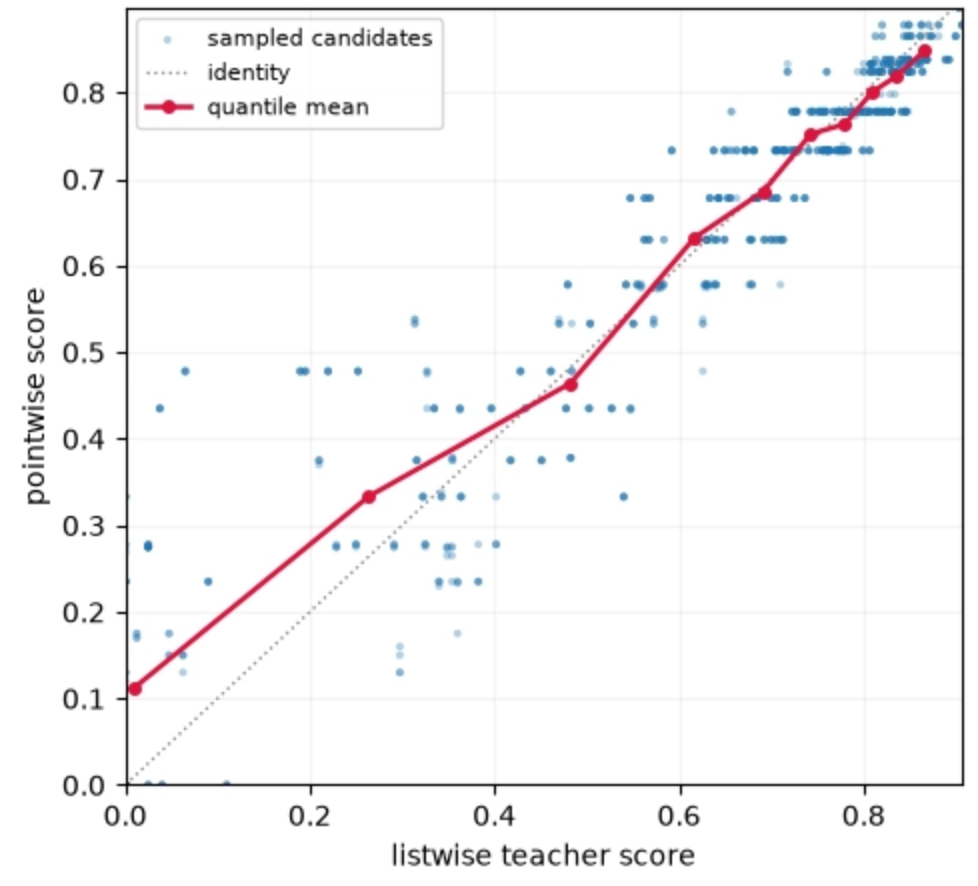}
    \caption{\textbf{Teacher--student consistency.}
    Rank consistency between the listwise teacher and the
    distilled pointwise student on held-out user--book pairs.}
    \label{fig:teacher_consistency}
\end{figure}

Because our method includes a distillation phase from a listwise teacher to a pointwise student, we measure their consistency after training on a held-out set of user--book pairs. As shown in Figure~\ref{fig:teacher_consistency}, the teacher and student achieve a spearman correlation of $0.95$ and rmse of $0.06$, indicating strong rank alignment after training. In this phase, the rubric writer and judge models are held frozen and sampled on the same set of training examples.

\section{Rubric Shuffling Ablation}

To validate that the rubric carries task-specific information, we setup an ablation where we score candidates using another user's rubric to confirm the efficacy of the rubric writer representation. We find a drop in normalized similarity score when shuffling rubrics from a different task. We used the same cached rubrics for evaluating both \methodname{} and the shuffled variant.

\begin{table*}[htbp]
\caption{\textbf{Rubric Shuffling on Amazon Reviews.} We use \methodname{} to generate rubrics for one (user, product) pair and use it review another (user, product) pair.}
\scriptsize
\centering
\setlength{\tabcolsep}{5pt}
\renewcommand{\arraystretch}{1.15}
\begin{tabular}{@{}l *{6}{c}@{}}
\toprule
\textbf{Method} & 1 & 2 & 4 & 8 & 16 & 32 \\
\midrule

\textbf{Ours (Support)}
& $0.35\;(0.022)$ & $0.38\;(0.025)$ & $0.39\;(0.027)$ & $0.40\;(0.028)$ & $0.41\;(0.028)$ & $\mathbf{0.43}\;(0.021)$ \\

Ours (Support) - Shuffled
& $0.35\;(0.022)$ & $0.37\;(0.024)$ & $0.37\;(0.025)$ & $0.37\;(0.026)$ & $0.37\;(0.026)$ & $0.37\;(0.026)$ \\

Oracle (Support)
& $0.35\;(0.022)$ & $0.43\;(0.025)$ & $0.49\;(0.027)$ & $0.54\;(0.027)$ & $0.58\;(0.026)$ & $0.62\;(0.025)$ \\

\bottomrule
\end{tabular}%
\label{tab:inference_shuffle}
\end{table*}

\section{Correlation of Baselines during Fine-Tuning}

\begin{table*}[h]
\caption{ \textbf{Correlation between training and oracle
scores during multi-LoRA at step 10.} Both score vectors are centered
within each eight-response group and pooled across 512 responses
from eight pairs per method. Oracle correlation is 1
by construction.}
\scriptsize
\centering
\setlength{\tabcolsep}{5pt}
\renewcommand{\arraystretch}{1.15}
\begin{tabular}{lcccccc}
\hline
\textbf{Method} & LLM Judge & LLM Rubric & Rubric Dropout & RLER & Ours & Oracle Rewards \\
\hline
Pearson $r$     & -0.03 & 0.15 & 0.19 & 0.16 & \textbf{0.41} & 1.00 \\
Spearman $\rho$ & -0.06 & 0.12 & 0.15 & 0.13 & \textbf{0.36} & 1.00 \\
\hline
\end{tabular}
\label{tab:multilora_correlation}
\end{table*}

We also see that the rubric (untrained) has a slightly better spearman correlation than the direct judge, indicating the benefit of the rubric based decomposition.

%% file: sections/dense_rewards.tex
\section{Alignment Objectives for Reward Function Fitting}
\label{app:reward_objectives}

Given predicted rewards $\hat{r}_{b,d}$ and gold rewards $r^{*}_{b,d}$ for $D$ candidate
responses to each of $B$ problems, several objectives can be used to fit the rubric writer and judge models. Each captures a different notion of agreement with the gold reward, which we can use as a reward function for RL optimization.

The first set of objectives measure the per-candidate deviation from the gold reward. These objectives include mean squared error (MSE)
\begin{equation}
\mathcal{R}_{\mathrm{MSE}} = -\frac{1}{BD} \sum_{b=1}^{B} \sum_{d=1}^{D}
\left( \hat{r}_{b,d} - r^{*}_{b,d}\right)^2 ,
\end{equation}
and soft-label cross entropy (CE)
\begin{equation}
\mathcal{R}_{\mathrm{CE}} = \frac{1}{BD} \sum_{b=1}^{B} \sum_{d=1}^{D}
\Big[\, r^{*}_{b,d} \log \hat{r}_{b,d}
+ \left(1 - r^{*}_{b,d}\right) \log\!\left(1 - \hat{r}_{b,d}\right) \Big] .
\end{equation}
These objectives encourage the proxy to be numerically calibrated to the gold reward function, with CE penalizing confident mistakes more sharply and MSE treating all deviations symmetrically.

Policy adaptation primarily depends on relative credit assignment among candidates, so another natural objective is judging how well the proxy reward preserves the ordering of the candidate
set. Writing $\hat{\mathbf{r}}_b = (\hat{r}_{b,1},\ldots,\hat{r}_{b,D})$ and
$\mathbf{r}^{*}_b = (r^{*}_{b,1},\ldots,r^{*}_{b,D})$ for the predicted and gold reward
vectors of problem $b$, we define the objective as
\begin{equation}
\mathcal{R}_{\mathrm{corr}} = \frac{1}{B} \sum_{b=1}^{B}
\rho\!\left(\hat{\mathbf{r}}_b, \mathbf{r}^{*}_b \right),
\label{eq:correlation_objective}
\end{equation}
where $\rho$ is a correlation objective such as Spearman, Kendall-$\tau$ (pairwise ranking), or Pearson.

A third family of objectives measures the efficacy of the proxy reward in
the way it is ultimately used, namely selecting among candidates. For a
fixed candidate-set size $n=D$, let
$\mathcal{A}_b = \arg\max_{d} \hat{r}_{b,d}$ be the set of candidates
attaining the highest predicted reward and let
$\bar{r}^{*}_b = \frac{1}{D}\sum_{d} r^{*}_{b,d}$. We define the normalized
best-of-$n$ reward as
\begin{equation}
\mathcal{R}_{\mathrm{BoK}}(D) = \frac{1}{B} \sum_{b=1}^{B}
\frac{\frac{1}{|\mathcal{A}_b|}\sum_{d \in \mathcal{A}_b} r^{*}_{b,d} - \bar{r}^{*}_b}
     {\max_{d} r^{*}_{b,d} - \bar{r}^{*}_b} .
\label{eq:bok_objective}
\end{equation}
We average the gold reward over the argmax set for tie-breaking. The
normalization places $0$ at random selection in expectation and $1$ at
oracle selection, so problems of differing difficulty and reward range
contribute comparably. To encourage strong selection performance across
candidate-set sizes, we use the harmonic best-of-$n$ objective,
\begin{equation}
\mathcal{R}_{\mathrm{HBoK}}
= \sum_{n=2}^{D} \frac{1}{n}\,\mathcal{R}_{\mathrm{BoK}}(n),
\label{eq:harmonic_bok_objective}
\end{equation}
where $\mathcal{R}_{\mathrm{BoK}}(n)$ is the same normalized objective
averaged over uniformly sampled subsets of $n$ candidates per problem,
with the baseline and oracle rewards computed within each subset.
The harmonic weights emphasize smaller candidate sets while retaining
contributions from larger ones. For each of the relative objectives,
candidate sets with no variation in their gold rewards carry no relative
credit-assignment information and are omitted or assigned zero weight;
this also excludes singleton sets.

\subsection{Dense Credit Assignment via Iterative Rubric Construction}
\label{app:dense_reward}
Thus far, we have treated rubric generation as a single-shot process: the rubric writer generates a complete set of criteria, after which the judge scores the candidate responses and receives a single terminal reward. Although this objective measures the quality of the resulting reward function, it provides limited information about which individual criteria contributed to its success. A useful criterion and a redundant or misleading criterion receive the same trajectory-level return. Can we instead assign credit to each criterion as the rubric is constructed, shaping the reward function~\citep{ng1999policy} for denser credit assignment and easier optimization?

\textbf{Sequential Rubric Generation.}
We formulate rubric writing as a sequential decision process. At step $t$, the rubric writer generates a new criterion $c_{b,t}$, conditioned on the support information $\Psi_b$ and the existing rubric prefix for problem $b$. Appending the criterion produces
\begin{equation}
\mathcal{C}_{b,t} = \mathcal{C}_{b,t-1} \cup \{c_{b,t}\},
\qquad
\mathcal{C}_{b,0} = \emptyset .
\label{eq:sequential-rubric}
\end{equation}
Each criterion contains a natural-language description, grading guidance, and an optional importance weight. The rubric writer may additionally emit a stopping action when it determines that the current rubric sufficiently captures the task objective.

After each criterion is added, the judge evaluates the query candidates using the current rubric prefix. Let
\begin{equation}
\hat{\mathbf{r}}_{b}^{\,,t} = \left( \hat{r}_{b,1}^{\,,t}, \ldots, \hat{r}_{b,D}^{\,,t} \right)
\label{eq:prefix-scores}
\end{equation}
denote the scores induced by $\mathcal{C}_{b,t}$, and let $\mathbf{r}^{*}_{b}$ denote the corresponding gold reward vector. We define the potential of a partial rubric as its agreement with the underlying reward:
\begin{equation}
\Phi_b\left(\mathcal{C}_{b,t}\right) = \rho\left( \hat{\mathbf{r}}_{b}^{\,,t}, \mathbf{r}^{*}_{b} \right),
\label{eq:rubric-potential}
\end{equation}
where $\rho$ may be Spearman, Kendall-Tau, or another downstream-aligned reward-learning objective. We define the potential of the empty rubric as zero, or as the performance of the unconditioned judge when such a baseline is available.

\textbf{Criterion-Level Reward Shaping.}
We assign each newly generated criterion a reward equal to its marginal contribution to the quality of the induced reward function:
\begin{equation}
\mathcal{R}^{\mathrm{dense}}_{t} = \frac{1}{B} \sum_{b=1}^{B} \left[ \Phi_b\left(\mathcal{C}_{b,t}\right) - \Phi_b\left(\mathcal{C}_{b,t-1}\right) \right].
\label{eq:dense-criterion-reward}
\end{equation}
A criterion receives positive reward when it improves agreement with the underlying objective, near-zero reward when it is redundant, and negative reward when it introduces an incorrect distinction or degrades credit assignment. This provides substantially denser supervision than applying the final correlation reward uniformly to every criterion in the completed rubric.

Importantly, this shaped reward preserves the original terminal objective. For a rubric containing $T$ criteria, the intermediate rewards telescope:
\begin{equation}
\sum_{t=1}^{T} \mathcal{R}^{\mathrm{dense}}_{t} = \frac{1}{B} \sum_{b=1}^{B} \left[ \Phi_b\left(\mathcal{C}_{b,T}\right) - \Phi_b\left(\mathcal{C}_{b,0}\right) \right].
\label{eq:dense-reward-telescoping}
\end{equation}
Thus, when the initial potential is fixed, maximizing the cumulative criterion-level reward is equivalent to maximizing the quality of the final rubric.

During meta-training, the potential is computed using oracle rewards on the held-out query set. At test time, oracle rewards are no longer required: the learned rubric writer generates criteria sequentially and applies its learned stopping behavior before the final rubric-conditioned judge scores candidate trajectories. When reward-labeled support examples are available, the same potential can additionally be evaluated on the support set to rerank alternative criteria online.

\begin{AIbox}{Sequential Rubric Construction Provides Dense Credit Assignment.}
By evaluating every rubric prefix, we reward each criterion according to its marginal improvement in reward agreement. These shaped rewards telescope to the original final-rubric objective while providing a denser and more localized learning signal for the rubric writer.
\end{AIbox}

%% file: sections/bandit.tex
\section{Reward Inference versus Direct Policy Adaptation in Synthetic Bandits}
\label{app:bandit}

\paragraph{Motivation and Problem Setup} As discussed in Section~\ref{sec:objectives}, we would like to consider how a policy should adapt given access to support information $\Psi_\tau$ for an unknown task. In this section, we defined a task as a markov decision process (MDP), but simplified this to a setting where only the reward function for a given state $s$ is unknown. We define a simpler version of the task $\tau$ as a set of states $S$ and its corresponding reward function $R_\tau(s), s \in S$. This reward function is unknown at deployment time (e.g encountering a new user) and we gain access to a support dataset $\Psi_\tau$. Our goal is to optimize a policy $\pi(a|s, \Psi_\tau)$ that maximizes the reward function $R_\tau$.

We would like to show that amplifying the verification-generation (VG) gap by inferring the target environment's reward function $R_\tau$ is more sample-efficient adaptation strategy than direct predicting the optimal action through policy adaptation, learning $\hat{\pi}(a|s, \Psi_\tau)$. We isolate and evaluate this underlying claim in a controlled, one step decision making problem in the form of a distribution of bandit tasks. Here, each bandit task $\tau$ represents a distinct environment (analogous to a specific user in the user simulation setting), and its arms represent candidate trajectories. At deployment, the learner receives a support set $\Psi_\tau$ comprising $p$ arms and their noisy scalar rewards $\{(s_i, R(s_i)\}_{i=1}^{p}, s_i \in S$. The goal is to select the optimal arm from the full set of $k$ candidates.  In this simplified setting, direct policy adaptation reduces to predicting an optimal arm distribution directly from the support set $\Psi_\tau$. Conversely, reward inference, the numerical analogue to our natural-language rubric paradigm, reconstructs a reward function for all $k$ arms before selecting the maximizer. 

Our task can be viewed as an extension of the best arm identification problem from \citet{audibert2010best}, where we consider a multi-task bandit setting and aim to identify the best arm for an unseen task, given access to the support set $\Psi_\tau$.

\paragraph{Task Distribution and Rewards.}
We design the task distribution to exhibit two complementary forms of structure: regularity shared across tasks and task-specific variation, which must be inferred from the support set at deployment. This prevents either source of information from being sufficient on its own and creates a controlled setting in which we can study how efficiently different adaptation strategies use support observations. If we consider the user simulation domain, this structure is readily present with humans maybe sharing a set of common values as a population (exemplified by RLHF having consistent agreement) but a set of personal as values that define their character.

We use $k=20$ equally spaced arm coordinates $x_i\in[-1,1]$. We then define the latent mean reward for each arm $i$ in task $\tau$ as
\begin{equation}
\mu_\tau(i) = \lambda f_{\mathrm{shared}}(x_i) + (1-\lambda) f_\tau(x_i), \lambda = 0.5
\end{equation}
The shared component is sampled once for each experimental seed and captures structure that can be transferred across tasks, whereas every task receives an independent task-specific component that must be identified from $\Psi_\tau$. For simplicity, we choose a weighting of $0.5$ in the convex combination to balance these two sources of variation.

We instantiate both components as one-hidden-layer random-feature networks,
\begin{equation}
f(x) = \sum_{m=1}^{h}a_m\tanh(w_mx+b_m), \qquad h=32,
\end{equation}
where $w_m\sim\mathcal{N}(0,3^2)$, $b_m\sim\mathcal{N}(0,1)$, and $a_m\sim\mathcal{N}(0,1/h)$. This construction produces a diverse family of smooth, nonlinear reward landscapes. 

Observed rewards are stochastic:
\begin{equation}
r_{\tau i} = \mu_\tau(i)+\epsilon_{\tau i}, \qquad \epsilon_{\tau i}\sim\mathcal{N}(0,\sigma_{\tau i}^2), \qquad \log\sigma_{\tau i}\sim\mathcal{N}(\log 0.1,0.25^2).
\end{equation}
The observation noise prevents the learner from treating individual support rewards as exact function values. Allowing the noise level to vary across task-arm pairs also models the fact that evaluations of different candidate trajectories may have different levels of uncertainty. 

For each task, the arms are randomly permuted, and the first $p$ arms form the support set $\Psi_\tau=\{(x_i,r_{\tau i})\}_{i=1}^{p}$. Thus, support arms are sampled uniformly without replacement.

Each seed contains 4,000 training tasks, 1,000 validation tasks, and 4,000 held-out test tasks. Together, these choices produce a controlled but nontrivial benchmark in which success requires both cross-task transfer and task-specific adaptation, while the support-set size $p$ directly controls the amount of deployment-time information available.

\paragraph{Evaluated Methods.} Next we discuss different methods that we compare with as a baseline in our evaluation for this task.

\textbf{Random:} Selects an arm uniformly, $\pi_{\mathrm{rand}}(i)=1/k$.

\textbf{Population Reward:} Pools the partial observations from the training tasks to estimate an arm-wise mean,
\begin{equation}
\widehat{\mu}_{\mathrm{pop}}(i)
=
\frac{
\sum_{\tau\in\mathcal{T}_{\mathrm{train}}}
\sum_{(j,r)\in\mathcal{D}_\tau}
\mathbb{I}[j=i]r
}{
\sum_{\tau\in\mathcal{T}_{\mathrm{train}}}
\sum_{(j,r)\in\mathcal{D}_\tau}
\mathbb{I}[j=i]
}.
\end{equation}
This baseline transfers population-level reward structure but does not condition on feedback from the held-out target task.

\textbf{Task Specific Reward Fitting:} This approach frames multi-task reward modeling through the lens of meta-learning, directly mirroring how we leverage support sets to infer specific user rubrics in Section~\ref{sec:objectives}. Learning a shared prior from task populations to accelerate reward inference has been broadly explored in multi-task and pre-trained Gaussian processes \citep{swersky2013multitask, wang2024pretrained, rasmussen2006gaussian} as well as meta-learning priors for bandits and regret minimization \citep{kveton2021meta, azizi2023meta, simchowitz2021bayesian, hsieh2023thompson}. 

For recovering the reward function, we fit a Gaussian prior over the distribution of rewards for each arm for a bandit task using a fixed support set $\Phi$ in which each task contributes $q=10$ observed arms. We estimate the prior mean as a pooled arm-wise estimate $\widehat{\boldsymbol{\mu}}_{\mathrm{pop}}$. We estimate the residual covariance $\widehat{\boldsymbol{C}}$ from all pairs of arms that are jointly observed in the training tasks. To ensure this empirical estimate is well-conditioned, we regularize it toward a structured radial basis function (RBF) kernel to produce our final prior covariance $\widetilde{\boldsymbol{C}}$. The regularization weight, kernel hyperparameters, and scalar observation-noise variance $\sigma_\epsilon^2$ are selected exclusively on validation tasks by leave-one-out Gaussian predictive likelihood. The resulting mean, covariance, and noise estimate are then frozen for the entire test evaluation.

For a held-out task with observed support set $\Psi_\tau$, Gaussian conditioning gives
\begin{equation}
\widehat{\boldsymbol{\mu}}_\tau
=
\widehat{\boldsymbol{\mu}}_{\mathrm{pop}}
+
\widetilde{\boldsymbol{C}}_{:,\Psi_\tau}
\left(
\widetilde{\boldsymbol{C}}_{\Psi_\tau,\Psi_\tau}
+
\sigma_\epsilon^2\boldsymbol{I}
\right)^{-1}
\left(
\boldsymbol{r}_{\tau,\Psi_\tau}
-
\widehat{\boldsymbol{\mu}}_{\mathrm{pop},\Psi_\tau}
\right).
\end{equation}
The same frozen prior is used for every test-time support size $p$, including $p=1$; the method is not refit or otherwise specialized for individual points on the evaluation curve.

\textbf{Test-Time-Only Reward Fitting:} As a reward-inference baseline without population transfer, we perform zero-mean Gaussian-process regression using only the held-out task's support set and a fixed RBF kernel,
\begin{equation}
k_{\mathrm{RBF}}(x,x')
=
\exp\!\left(-\frac{(x-x')^2}{2\ell^2}\right),
\qquad \ell=0.45,
\end{equation}
with ridge $0.01$. This baseline imposes smoothness but learns neither a population mean nor a covariance from the training tasks.

\textbf{Direct Prediction:} A permutation-invariant set encoder maps the same test-time support set $\Psi_\tau$ of $(x_i,r_{\tau i})$ pairs directly to logits over the $k$ arms. We train a separate predictor for each support size $p$. The \emph{seen-arm} variant is supervised by the arm with the highest noisy reward among the observed arms. This matches the optimization procedure of the policy gradient algorithm ReST~\citep{gulcehre2023reinforcedselftrainingrestlanguage}. We also define a stronger \emph{oracle} variant, which is supervised by the true optimum arm (arm with highest expected reward),
\begin{equation}
i_\tau^\star=\arg\max_{i\in[k]}\mu_\tau(i),
\end{equation}
and therefore receives privileged labels during training. At test time, both variants receive only the same $p$ noisy rewards as the reward-based methods. We retain dropout for $20$ forward passes and average their argmax votes.

\paragraph{Evaluation.}
Reward estimates are converted to policies by a tie-weighted argmax, emulating the test-time inference strategy of best-of-n sampling~\citep{snell2024scalingllmtesttimecompute}. We report simple pseudo-regret,
\begin{equation}
R_\tau(\pi)
=
\max_{i\in[k]}\mu_\tau(i)
-
\mathbb{E}_{\hat{i}\sim\pi(\cdot\mid\Psi_\tau)}
\left[\mu_\tau(\hat{i})\right],
\end{equation}
and its range-normalized counterpart. Both metrics are computed from latent mean rewards rather than noisy observations.

\begin{figure}[H]
\centering
\includegraphics[width=\textwidth]{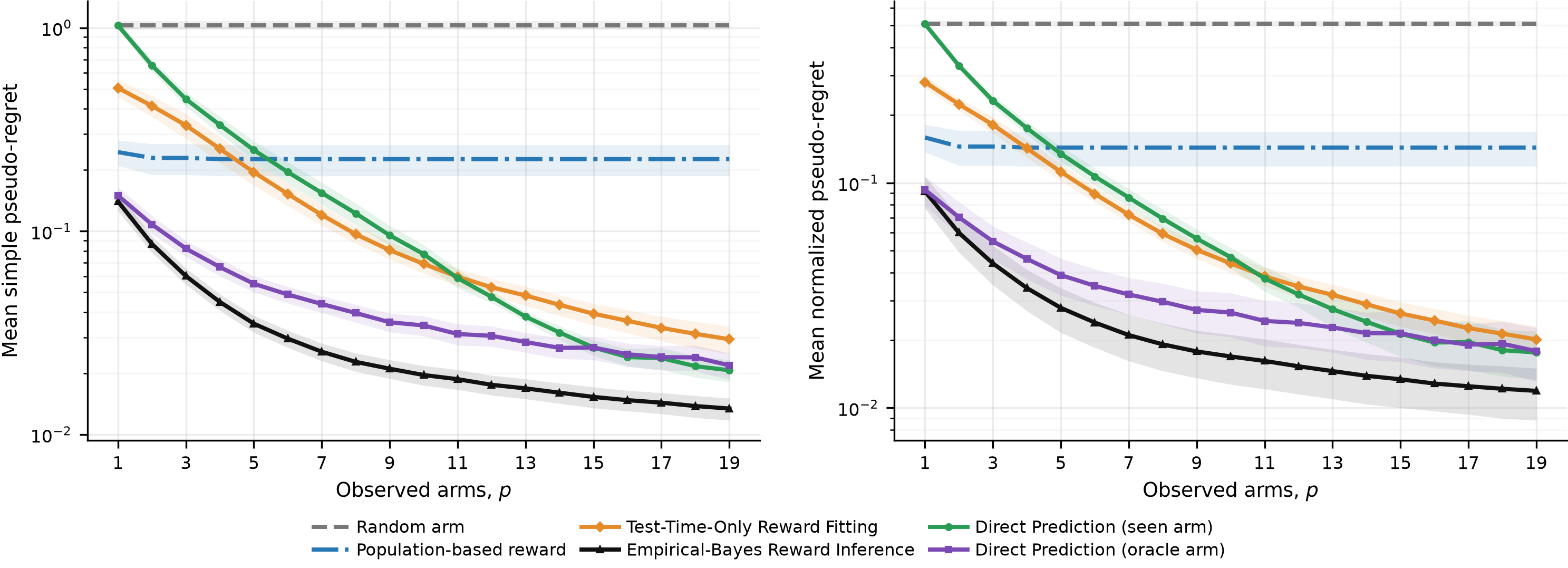}
\caption{
\textbf{Reward inference (empirical Bayes) improves adaptation to unseen tasks in a multi-task bandit setting.}
Simple pseudo-regret (left) and normalized pseudo-regret (right) as the number of observed arms $p$ increases; lower is better.
}
\label{fig:neural-bandits}
\end{figure}

Across the number of observed arms, task-specific reward inference achieves lower raw and normalized pseudo-regret than both direct predictors. This comparison is deliberately favorable to direct prediction: the oracle model is trained with the true optimal arm for every training task, which is not provided to the task-specific reward fitting. The reward model nevertheless benefits from a more informative intermediate representation of the objective. Rather than compressing the limited support set $\Psi_\tau$ immediately into a singular action policy, it uses each observed reward to update the estimated values of all related arms.

The population and test-time-only baselines isolate the two ingredients of this advantage. The population mean transfers shared structure but cannot adapt to the current task, whereas the test-time only reward fitting function adapts without learning the population's underlying reward statistics. The task-specific reward fitting model combines both: it learns a reusable function-space prior and conditions that prior on the current support set. Because the true rewards are generated by random neural networks rather than by the RBF model, the result does not rely on knowing the correct parametric family. This result is consistent with our hypothesis in Section~\ref{sec:objectives}: an explicit reward estimate yields lower regret than direct action prediction. 

The posterior over task rewards after observing the task data the action minimizing the expected simple regret is given by the Bayes decision rule: 
\begin{equation}
\hat a^* = \arg\max_{a} \mathbb{E}[R_{\tau}(a) | \Psi_\tau]
\end{equation}
Thus, in the ideal infinite-data/infinite-capacity limit, there is no fundamental reason that explicitly reconstructing the reward vector must beat direct policy inference. So reward inference and direct action prediction are not fundamentally different in the Bayes-optimal limit; both can represent the same decision rule. Our hypothesis is that explicitly modeling the task reward provides a better finite-sample inductive bias when rewards possess reusable cross-task structure. Figure~\ref{fig:neural-bandits} shows evidence for this finite-data hypothesis. 

\begin{AIbox}{Reward inference yields lower regret than direct action prediction.}
In this controlled bandit setting, optimizing for an inferred reward function yields lower regret than predicting the optimal action directly from the task's support set, even when the direct predictor receives privileged training labels.
\end{AIbox}

%% file: references.bib
@misc{brown2020languagemodelsfewshotlearners,
      title={Language Models are Few-Shot Learners},
      author={Tom B. Brown and Benjamin Mann and Nick Ryder and Melanie Subbiah and Jared Kaplan and Prafulla Dhariwal and Arvind Neelakantan and Pranav Shyam and Girish Sastry and Amanda Askell and Sandhini Agarwal and Ariel Herbert-Voss and Gretchen Krueger and Tom Henighan and Rewon Child and Aditya Ramesh and Daniel M. Ziegler and Jeffrey Wu and Clemens Winter and Christopher Hesse and Mark Chen and Eric Sigler and Mateusz Litwin and Scott Gray and Benjamin Chess and Jack Clark and Christopher Berner and Sam McCandlish and Alec Radford and Ilya Sutskever and Dario Amodei},
      year={2020},
      eprint={2005.14165},
      archivePrefix={arXiv},
      primaryClass={cs.CL},
      url={https://arxiv.org/abs/2005.14165},
}

@misc{kimiteam2026kimik3openfrontier,
      title={Kimi K3: Open Frontier Intelligence},
      author={Tongtong Bai and Yifan Bai and Yiping Bao and M. C. and Jianfeng Cai and Xinyuan Cai and Peizhou Cao and Yuxuan Cao and Ziwei Chai and Y. Charles and H. S. Che and Guanduo Chen and Guangyu Chen and Guanzheng Chen and Huarong Chen and Jia Chen and Jianlong Chen and Jun Chen and Kexin Chen and Peng Chen and Ruijue Chen and Wentao Chen and Xin Chen and Yang Chen and Yanru Chen and Yifei Chen and Yingjiang Chen and Yuankun Chen and Yujie Chen and Yutian Chen and Zhirong Chen and Dazhi Cheng and Yean Cheng and Jialei Cui and Jingbing Cui and Anqi Dai and Jiaqi Deng and Hao Ding and Rui Ding and Shaofeng Ding and Mengfan Dong and Mengnan Dong and Yuhao Dong and Yuxin Dong and Angang Du and Chenzhuang Du and Dikang Du and Jusen Du and Yulun Du and Yu Fan and Jing Feng and Qiulin Feng and Yichen Feng and Kelin Fu and Qiang Fu and Fuxuan Gao and Hongcheng Gao and Jingyue Gao and Tong Gao and Weijia Gao and Shangyi Geng and Jie Gong and Linhu Gong and Shengao Gong and Xiaochen Gong and Qizheng Gu and Yicheng Gu and Shuhao Guan and Haiqing Guo and Shiqi Guo and Xiang Guo and Zhengyan Guo and Beixi Hao and Wenxin Hao and Xiaoru Hao and Dailan He and Haotian He and Lehan He and Qi He and Weiran He and Xinran He and Xinyi He and Yibo He and Yunjia He and Chao Hong and Tiange Hong and Hao Hu and Jiaxi Hu and Ruikun Hu and Weiming Hu and Yangyang Hu and Zhenxing Hu and Liang Hua and Jinbin Huang and Ke Huang and Ruiyuan Huang and Siying Huang and Weixiao Huang and Yan Huang and Zhengjie Huang and Zhiqi Huang and Yulong Hui and Chaobo Jia and Yutong Jiang and Zhejun Jiang and Zuoyou Jiang and Wenyi Jin and Xinyi Jin and Yu Jing and Huanjun Kong and Guokun Lai and Aidi Li and Cheng Li and Chengyuan Li and Cong Li and Fang Li and Guanyu Li and Haoyang Li and Jia Li and Junxiong Li and Lei Li and Letian Li and Lincan Li and Weihong Li and Wentao Li and Xintong Li and Yang Li and Yishen Li and Yiwei Li and Yuxiao Li and Zhaowei Li and Zhaoxi Li and Zheming Li and Zhengxiao Li and Zhiyuan Li and Jiawei Lin and Xiaohan Lin and Yibo Lin and Zichao Lin and Ziyan Lin and Bill Liu and Boxiao Liu and Chuan Liu and Liang Liu and Shaowei Liu and Shudong Liu and Shuran Liu and Tianwei Liu and Weizhou Liu and Yangyang Liu and Yanming Liu and Yibo Liu and Yipeng Liu and Zhengying Liu and Zhiheng Liu and Enzhe Lu and Haoyu Lu and Linqiang Lu and Tingzhan Lu and Zhiyuan Lu and Aotian Luo and G. Luo and Junyu Luo and Yifan Luo and B. Lyu and Wenzhou Lyu and Shaoguang Mao and Yuan Mei and Xin Men and Minqing Ni and Yixuan Niu and Siyuan Pan and Shujun Peng and Zhangyang Qi and Ruoyu Qin and ZeChao Qin and Zeyu Qin and Haiquan Qiu and Jianxin Qiu and Jiezhong Qiu and Bowen Qu and Yuhao Qu and Zeyu Shang and Youbo Shao and Han Shen and Jincheng Shi and Juanfeng Shi and Lidong Shi and Shengyuan Shi and Wingchun Siu and Pengwei Song and Xiaoxi Song and Jianlin Su and Yunfeng Su and Zhaochen Su and Lin Sui and Jingsong Sun and Junyao Sun and Shaoning Sun and Shuzhe Sun and Tongyu Sun and Yujun Sun and Yunpeng Tai and Chuning Tang and Heyi Tang and Sirui Tang and Zecheng Tang and Chaoran Tian and Rongpeng Tian and Yu Tian and Wei Tu and Chensi Wang and Chuang Wang and Chunjie Wang and Dinglu Wang and Feng Wang and Hailong Wang and Haiming Wang and Hao Wang and Hao Wang and Huaqing Wang and Hui Wang and Jiayi Wang and Jinglong Wang and Jinhong Wang and Jiuzheng Wang and Linian Wang and Shaobo Wang and Shenzhi Wang and Shuyi Wang and Si Wang and Siyuan Wang and Tianfu Wang and Wenjue Wang and Xingran Wang and Xinmei Wang and Xinyuan Wang and Xusheng Wang and Yalin Wang and Yangkun Wang and Yao Wang and Yaoyu Wang and Yejie Wang and Yiqin Wang and Yucheng Wang and Yuzhi Wang and Zhaoji Wang and Zhaowei Wang and Zhengtao Wang and Zhenhao Wang and Zhongsheng Wang and Zifan Wang and Chu Wei and Ming Wei and Shouxin Wei and Zichen Wen and Fan Wu and Haoning Wu and Rucong Wu and Wenhao Wu and Xiaoxue Wu and Yingcong Wu and Yongqi Wu and Yuxin Wu and Zijian Wu and Xinglang Xian and Chenxuan Xiang and Yuye Xiang and Bocheng Xiao and Chenjun Xiao and Xin Xiao and Jin Xie and Xiaotong Xie and Yifeng Xie and Zhe Xie and Bowei Xing and Yiming Xiong and Baosheng Xu and Boyu Xu and Jiale Xu and Jianfan Xu and Jing Xu and Jinjing Xu and L. H. Xu and Qingtao Xu and Shuyao Xu and Suting Xu and Tiantian Xu and Tianxiang Xu and Weixin Xu and Xinran Xu and Yangchuan Xu and Ye Xu and Yueni Xu and Ziyao Xu and Haonan Xue and Junjie Yan and Yaoyao Yan and Fan Yang and Guangyao Yang and Hao Yang and Junwei Yang and Ruoyu Yang and Wenjie Yang and Xiaofei Yang and Xinyu Yang and Yi Yang and Yiling Yang and Ying Yang and Yuchen Yang and Zhen Yang and Zhilin Yang and Zian Yang and Zuhao Yang and Haotian Yao and Dan Ye and Haoran Ye and Wenjie Ye and Zhanbo Ye and Bohong Yin and Haoxiang Yin and Xietong Yin and Chengzhen Yu and Haozhen Yu and Longhui Yu and Shengnan Yu and Shuying Yu and Tianxiang Yu and Enming Yuan and Mengjie Yuan and Tongtian Yue and Wei Yue and Yang Yue and Dunyuan Zha and Haobing Zhan and B. H. Zhang and Dehao Zhang and Fei Zhang and Hao Zhang and Haoyuan Zhang and Huanyu Zhang and Jiapei Zhang and Jiaxuan Zhang and Jin Zhang and Kaiyi Zhang and Miaozhen Zhang and Puqi Zhang and Qinglei Zhang and Rong Zhang and Rui Zhang and Shaoshuai Zhang and Shiyi Zhang and Xiaobin Zhang and Xiaoyun Zhang and Y. Zhang and Yangkun Zhang and Ye Zhang and Yichi Zhang and Yikun Zhang and Yizhi Zhang and Yongting Zhang and Yu Zhang and Yutao Zhang and Yutong Zhang and Zheng Zhang and Zijing Zhang and Bin Zhao and Chenguang Zhao and Feifan Zhao and Jinglun Zhao and Jinxiang Zhao and Shuai Zhao and Wenshuo Zhao and Xiangyu Zhao and Xuanle Zhao and Yikai Zhao and Zijia Zhao and Haozhi Zheng and Huabin Zheng and Ruihan Zheng and Shaojie Zheng and Tengyang Zheng and Haofeng Zhong and Lei Zhong and Longguang Zhong and M. Zhou and Qiankang Zhou and Runjie Zhou and Ruozhang Zhou and Xinyu Zhou and Yiqiao Zhou and Zaida Zhou and Jinguo Zhu and Liya Zhu and Xinhao Zhu and Yangjunfeng Zhu and Yuxuan Zhu and Zhen Zhu and Chen Zhuang and Weiyu Zhuang and Xinxing Zu and Kimi Team},
      year={2026},
      eprint={2607.24653},
      archivePrefix={arXiv},
      primaryClass={cs.CL},
      url={https://arxiv.org/abs/2607.24653},
}

@article{Allen_2020,
   title={Rapid trial-and-error learning with simulation supports flexible tool use and physical reasoning},
   volume={117},
   ISSN={1091-6490},
   url={http://dx.doi.org/10.1073/pnas.1912341117},
   DOI={10.1073/pnas.1912341117},
   number={47},
   journal={Proceedings of the National Academy of Sciences},
   publisher={National Academy of Sciences},
   author={Allen, Kelsey R. and Smith, Kevin A. and Tenenbaum, Joshua B.},
   year={2020},
   month=Nov, pages={29302–29310} }

@misc{setlur2025e3learningexploreenables,
      title={e3: Learning to Explore Enables Extrapolation of Test-Time Compute for LLMs},
      author={Amrith Setlur and Matthew Y. R. Yang and Charlie Snell and Jeremy Greer and Ian Wu and Virginia Smith and Max Simchowitz and Aviral Kumar},
      year={2025},
      eprint={2506.09026},
      archivePrefix={arXiv},
      primaryClass={cs.LG},
      url={https://arxiv.org/abs/2506.09026},
}

@misc{lee2025feedbackdescentopenendedtext,
      title={Feedback Descent: Open-Ended Text Optimization via Pairwise Comparison},
      author={Yoonho Lee and Joseph Boen and Chelsea Finn},
      year={2025},
      eprint={2511.07919},
      archivePrefix={arXiv},
      primaryClass={cs.LG},
      url={https://arxiv.org/abs/2511.07919},
}

@misc{lee2026metaharnessendtoendoptimizationmodel,
      title={Meta-Harness: End-to-End Optimization of Model Harnesses},
      author={Yoonho Lee and Roshen Nair and Qizheng Zhang and Kangwook Lee and Omar Khattab and Chelsea Finn},
      year={2026},
      eprint={2603.28052},
      archivePrefix={arXiv},
      primaryClass={cs.AI},
      url={https://arxiv.org/abs/2603.28052},
}

@misc{madaan2023selfrefineiterativerefinementselffeedback,
      title={Self-Refine: Iterative Refinement with Self-Feedback},
      author={Aman Madaan and Niket Tandon and Prakhar Gupta and Skyler Hallinan and Luyu Gao and Sarah Wiegreffe and Uri Alon and Nouha Dziri and Shrimai Prabhumoye and Yiming Yang and Shashank Gupta and Bodhisattwa Prasad Majumder and Katherine Hermann and Sean Welleck and Amir Yazdanbakhsh and Peter Clark},
      year={2023},
      eprint={2303.17651},
      archivePrefix={arXiv},
      primaryClass={cs.CL},
      url={https://arxiv.org/abs/2303.17651},
}

@misc{song2025mindgapexaminingselfimprovement,
      title={Mind the Gap: Examining the Self-Improvement Capabilities of Large Language Models},
      author={Yuda Song and Hanlin Zhang and Carson Eisenach and Sham Kakade and Dean Foster and Udaya Ghai},
      year={2025},
      eprint={2412.02674},
      archivePrefix={arXiv},
      primaryClass={cs.CL},
      url={https://arxiv.org/abs/2412.02674},
}

@misc{agarwal2024manyshotincontextlearning,
      title={Many-Shot In-Context Learning},
      author={Rishabh Agarwal and Avi Singh and Lei M. Zhang and Bernd Bohnet and Luis Rosias and Stephanie Chan and Biao Zhang and Ankesh Anand and Zaheer Abbas and Azade Nova and John D. Co-Reyes and Eric Chu and Feryal Behbahani and Aleksandra Faust and Hugo Larochelle},
      year={2024},
      eprint={2404.11018},
      archivePrefix={arXiv},
      primaryClass={cs.LG},
      url={https://arxiv.org/abs/2404.11018},
}

@misc{yu2019metainversereinforcementlearningprobabilistic,
      title={Meta-Inverse Reinforcement Learning with Probabilistic Context Variables},
      author={Lantao Yu and Tianhe Yu and Chelsea Finn and Stefano Ermon},
      year={2019},
      eprint={1909.09314},
      archivePrefix={arXiv},
      primaryClass={cs.LG},
      url={https://arxiv.org/abs/1909.09314},
}

@misc{mu2024rulebasedrewardslanguage,
      title={Rule Based Rewards for Language Model Safety},
      author={Tong Mu and Alec Helyar and Johannes Heidecke and Joshua Achiam and Andrea Vallone and Ian Kivlichan and Molly Lin and Alex Beutel and John Schulman and Lilian Weng},
      year={2024},
      eprint={2411.01111},
      archivePrefix={arXiv},
      primaryClass={cs.AI},
      url={https://arxiv.org/abs/2411.01111},
}

@misc{wu2026humanlmsimulatingusersstate,
      title={HumanLM: Simulating Users with State Alignment Beats Response Imitation},
      author={Shirley Wu and Evelyn Choi and Arpandeep Khatua and Zhanghan Wang and Joy He-Yueya and Tharindu Cyril Weerasooriya and Wei Wei and Diyi Yang and Jure Leskovec and James Zou},
      year={2026},
      eprint={2603.03303},
      archivePrefix={arXiv},
      primaryClass={cs.CL},
      url={https://arxiv.org/abs/2603.03303},
}

@misc{wang2024mmlusrbenchmarkstresstestingreasoning,
      title={{MMLU-SR}: A Benchmark for Stress-Testing Reasoning Capability of Large Language Models},
      author={Wentian Wang and Sarthak Jain and Paul Kantor and Jacob Feldman and Lazaros Gallos and Hao Wang},
      year={2024},
      eprint={2406.15468},
      archivePrefix={arXiv},
      primaryClass={cs.CL},
      url={https://arxiv.org/abs/2406.15468},
}

@misc{allal2025smollm2smolgoesbig,
      title={SmolLM2: When Smol Goes Big -- Data-Centric Training of a Small Language Model},
      author={Loubna Ben Allal and Anton Lozhkov and Elie Bakouch and Gabriel Martín Blázquez and Guilherme Penedo and Lewis Tunstall and Andrés Marafioti and Hynek Kydlíček and Agustín Piqueres Lajarín and Vaibhav Srivastav and Joshua Lochner and Caleb Fahlgren and Xuan-Son Nguyen and Clémentine Fourrier and Ben Burtenshaw and Hugo Larcher and Haojun Zhao and Cyril Zakka and Mathieu Morlon and Colin Raffel and Leandro von Werra and Thomas Wolf},
      year={2025},
      eprint={2502.02737},
      archivePrefix={arXiv},
      primaryClass={cs.CL},
      url={https://arxiv.org/abs/2502.02737},
}

@misc{wei2023chainofthoughtpromptingelicitsreasoning,
      title={Chain-of-Thought Prompting Elicits Reasoning in Large Language Models},
      author={Jason Wei and Xuezhi Wang and Dale Schuurmans and Maarten Bosma and Brian Ichter and Fei Xia and Ed Chi and Quoc Le and Denny Zhou},
      year={2023},
      eprint={2201.11903},
      archivePrefix={arXiv},
      primaryClass={cs.CL},
      url={https://arxiv.org/abs/2201.11903},
}

@misc{yang2026nemotroncascade2posttrainingllms,
      title={Nemotron-Cascade 2: Post-Training LLMs with Cascade RL and Multi-Domain On-Policy Distillation},
      author={Zhuolin Yang and Zihan Liu and Yang Chen and Wenliang Dai and Boxin Wang and Sheng-Chieh Lin and Chankyu Lee and Yangyi Chen and Dongfu Jiang and Jiafan He and Renjie Pi and Grace Lam and Nayeon Lee and Alexander Bukharin and Mohammad Shoeybi and Bryan Catanzaro and Wei Ping},
      year={2026},
      eprint={2603.19220},
      archivePrefix={arXiv},
      primaryClass={cs.CL},
      url={https://arxiv.org/abs/2603.19220},
}

@misc{trabucco2021conservativeobjectivemodelseffective,
      title={Conservative Objective Models for Effective Offline Model-Based Optimization},
      author={Brandon Trabucco and Aviral Kumar and Xinyang Geng and Sergey Levine},
      year={2021},
      eprint={2107.06882},
      archivePrefix={arXiv},
      primaryClass={cs.LG},
      url={https://arxiv.org/abs/2107.06882},
}

@misc{huang2024selfimprovementlanguagemodelssharpening,
      title={Self-Improvement in Language Models: The Sharpening Mechanism},
      author={Audrey Huang and Adam Block and Dylan J. Foster and Dhruv Rohatgi and Cyril Zhang and Max Simchowitz and Jordan T. Ash and Akshay Krishnamurthy},
      year={2024},
      eprint={2412.01951},
      archivePrefix={arXiv},
      primaryClass={cs.AI},
      url={https://arxiv.org/abs/2412.01951},
}

@misc{kazemnejad2025vinepporefiningcreditassignment,
      title={VinePPO: Refining Credit Assignment in RL Training of LLMs},
      author={Amirhossein Kazemnejad and Milad Aghajohari and Eva Portelance and Alessandro Sordoni and Siva Reddy and Aaron Courville and Nicolas Le Roux},
      year={2025},
      eprint={2410.01679},
      archivePrefix={arXiv},
      primaryClass={cs.LG},
      url={https://arxiv.org/abs/2410.01679},
}

@misc{snell2024scalingllmtesttimecompute,
      title={Scaling LLM Test-Time Compute Optimally can be More Effective than Scaling Model Parameters},
      author={Charlie Snell and Jaehoon Lee and Kelvin Xu and Aviral Kumar},
      year={2024},
      eprint={2408.03314},
      archivePrefix={arXiv},
      primaryClass={cs.LG},
      url={https://arxiv.org/abs/2408.03314},
}

@misc{Bertsimas2022AnEA,
  title={An Exact and Interpretable Solution to Wordle},
  author={Dimitris Bertsimas and Alex Paskov},
  year={2022},
  url={https://api.semanticscholar.org/CorpusID:252403210}
}

@article{hou2024bridging,
  title={Bridging Language and Items for Retrieval and Recommendation},
  author={Hou, Yupeng and Li, Jiacheng and He, Zhankui and Yan, An and Chen, Xiusi and McAuley, Julian},
  journal={arXiv preprint arXiv:2403.03952},
  year={2024}
}

@misc{venkatraman2026recursiveselfaggregationunlocksdeep,
      title={Recursive Self-Aggregation Unlocks Deep Thinking in Large Language Models},
      author={Siddarth Venkatraman and Vineet Jain and Sarthak Mittal and Vedant Shah and Johan Obando-Ceron and Yoshua Bengio and Brian R. Bartoldson and Bhavya Kailkhura and Guillaume Lajoie and Glen Berseth and Nikolay Malkin and Moksh Jain},
      year={2026},
      eprint={2509.26626},
      archivePrefix={arXiv},
      primaryClass={cs.LG},
      url={https://arxiv.org/abs/2509.26626},
}

@misc{zheng2023judgingllmasajudgemtbenchchatbot,
      title={Judging LLM-as-a-Judge with MT-Bench and Chatbot Arena},
      author={Lianmin Zheng and Wei-Lin Chiang and Ying Sheng and Siyuan Zhuang and Zhanghao Wu and Yonghao Zhuang and Zi Lin and Zhuohan Li and Dacheng Li and Eric P. Xing and Hao Zhang and Joseph E. Gonzalez and Ion Stoica},
      year={2023},
      eprint={2306.05685},
      archivePrefix={arXiv},
      primaryClass={cs.CL},
      url={https://arxiv.org/abs/2306.05685},
}

@misc{gao2022scalinglawsrewardmodel,
      title={Scaling Laws for Reward Model Overoptimization},
      author={Leo Gao and John Schulman and Jacob Hilton},
      year={2022},
      eprint={2210.10760},
      archivePrefix={arXiv},
      primaryClass={cs.LG},
      url={https://arxiv.org/abs/2210.10760},
}

@misc{hu2021loralowrankadaptationlarge,
      title={LoRA: Low-Rank Adaptation of Large Language Models},
      author={Edward J. Hu and Yelong Shen and Phillip Wallis and Zeyuan Allen-Zhu and Yuanzhi Li and Shean Wang and Lu Wang and Weizhu Chen},
      year={2021},
      eprint={2106.09685},
      archivePrefix={arXiv},
      primaryClass={cs.CL},
      url={https://arxiv.org/abs/2106.09685},
}

@misc{shao2026drtulureinforcementlearning,
      title={DR Tulu: Reinforcement Learning with Evolving Rubrics for Deep Research},
      author={Rulin Shao and Akari Asai and Shannon Zejiang Shen and Hamish Ivison and Varsha Kishore and Jingming Zhuo and Xinran Zhao and Molly Park and Samuel G. Finlayson and David Sontag and Tyler Murray and Sewon Min and Pradeep Dasigi and Luca Soldaini and Faeze Brahman and Wen-tau Yih and Tongshuang Wu and Luke Zettlemoyer and Yoon Kim and Hannaneh Hajishirzi and Pang Wei Koh},
      year={2026},
      eprint={2511.19399},
      archivePrefix={arXiv},
      primaryClass={cs.CL},
      url={https://arxiv.org/abs/2511.19399},
}

@misc{yang2026rubricdropoutsimpleway,
      title={Rubric Dropout: A Simple Way to Mitigate Reward Hacking in Rubric-as-Reward RL},
      author={Minglai Yang and Xinyu Guo and Utkarsh Tyagi and Mian Zhang and Razvan Dumitru and Sunjie Hou and Yunzhong He and Daniel Yue Zhang and Ying Liu},
      year={2026},
      eprint={2608.11669},
      archivePrefix={arXiv},
      primaryClass={cs.LG},
      url={https://arxiv.org/abs/2608.11669},
}

@misc{yu2025dapoopensourcellmreinforcement,
      title={DAPO: An Open-Source LLM Reinforcement Learning System at Scale},
      author={Qiying Yu and Zheng Zhang and Ruofei Zhu and Yufeng Yuan and Xiaochen Zuo and Yu Yue and Weinan Dai and Tiantian Fan and Gaohong Liu and Lingjun Liu and Xin Liu and Haibin Lin and Zhiqi Lin and Bole Ma and Guangming Sheng and Yuxuan Tong and Chi Zhang and Mofan Zhang and Wang Zhang and Hang Zhu and Jinhua Zhu and Jiaze Chen and Jiangjie Chen and Chengyi Wang and Hongli Yu and Yuxuan Song and Xiangpeng Wei and Hao Zhou and Jingjing Liu and Wei-Ying Ma and Ya-Qin Zhang and Lin Yan and Mu Qiao and Yonghui Wu and Mingxuan Wang},
      year={2025},
      eprint={2503.14476},
      archivePrefix={arXiv},
      primaryClass={cs.LG},
      url={https://arxiv.org/abs/2503.14476},
}

@misc{gunjal2025rubrics,
  title         = {Rubrics as Rewards: Reinforcement Learning Beyond Verifiable Domains},
  author        = {Anisha Gunjal and Anthony Wang and Elaine Lau and Vaskar Nath and Yunzhong He and Bing Liu and Sean Hendryx},
  year          = {2025},
  eprint        = {2507.17746},
  archivePrefix = {arXiv},
  primaryClass  = {cs.CL},
  url           = {https://arxiv.org/abs/2507.17746}
}

@misc{bai2022constitutional,
  title         = {Constitutional AI: Harmlessness from AI Feedback},
  author        = {Yuntao Bai and Saurav Kadavath and Sandipan Kundu and Amanda Askell and Jackson Kernion and Andy Jones and Anna Chen and Anna Goldie and Azalia Mirhoseini and Cameron McKinnon and others},
  year          = {2022},
  eprint        = {2212.08073},
  archivePrefix = {arXiv},
  primaryClass  = {cs.CL},
  url           = {https://arxiv.org/abs/2212.08073}
}

@misc{zuo2025ttrl,
  title         = {TTRL: Test-Time Reinforcement Learning},
  author        = {Yuxin Zuo and Kaiyan Zhang and Shang Qu and Li Sheng and Xuekai Zhu and Biqing Qi and Youbang Sun and Ganqu Cui and Ning Ding and Bowen Zhou},
  year          = {2025},
  eprint        = {2504.16084},
  archivePrefix = {arXiv},
  primaryClass  = {cs.CL},
  url           = {https://arxiv.org/abs/2504.16084}
}

@misc{akyurek2024ttt,
  title         = {The Surprising Effectiveness of Test-Time Training for Abstract Reasoning},
  author        = {Ekin Aky{\"u}rek and Mehul Damani and Linlu Qiu and Han Guo and Yoon Kim and Jacob Andreas},
  year          = {2024},
  eprint        = {2411.07279},
  archivePrefix = {arXiv},
  primaryClass  = {cs.AI},
  url           = {https://arxiv.org/abs/2411.07279}
}

@misc{shinn2023reflexion,
  title         = {Reflexion: Language Agents with Verbal Reinforcement Learning},
  author        = {Noah Shinn and Federico Cassano and Edward Berman and Ashwin Gopinath and Karthik Narasimhan and Shunyu Yao},
  year          = {2023},
  eprint        = {2303.11366},
  archivePrefix = {arXiv},
  primaryClass  = {cs.AI},
  url           = {https://arxiv.org/abs/2303.11366}
}

@misc{yuksekgonul2024textgrad,
  title         = {TextGrad: Automatic ``Differentiation'' via Text},
  author        = {Mert Yuksekgonul and Federico Bianchi and Joseph Boen and Sheng Liu and Zhi Huang and Carlos Guestrin and James Zou},
  year          = {2024},
  eprint        = {2406.07496},
  archivePrefix = {arXiv},
  primaryClass  = {cs.CL},
  url           = {https://arxiv.org/abs/2406.07496}
}

@misc{khattab2023dspy,
  title         = {DSPy: Compiling Declarative Language Model Calls into Self-Improving Pipelines},
  author        = {Omar Khattab and Arnav Singhvi and Paridhi Maheshwari and Zhiyuan Zhang and Keshav Santhanam and Sri Vardhamanan and Saiful Haq and Ashutosh Sharma and Thomas T. Joshi and Hanna Moazam and Heather Miller and Matei Zaharia and Christopher Potts},
  year          = {2023},
  eprint        = {2310.03714},
  archivePrefix = {arXiv},
  primaryClass  = {cs.CL},
  url           = {https://arxiv.org/abs/2310.03714}
}

@inproceedings{ziebart2008maxent,
  title     = {Maximum Entropy Inverse Reinforcement Learning},
  author    = {Ziebart, Brian D. and Maas, Andrew and Bagnell, J. Andrew and Dey, Anind K.},
  booktitle = {Proceedings of the 23rd AAAI Conference on Artificial Intelligence},
  pages     = {1433--1438},
  year      = {2008}
}

@misc{xu2019metairl,
  title         = {Learning a Prior over Intent via Meta-Inverse Reinforcement Learning},
  author        = {Kelvin Xu and Ellis Ratner and Anca Dragan and Sergey Levine and Chelsea Finn},
  year          = {2019},
  eprint        = {1805.12573},
  archivePrefix = {arXiv},
  primaryClass  = {cs.LG},
  url           = {https://arxiv.org/abs/1805.12573}
}

@misc{kwon2023reward,
  title         = {Reward Design with Language Models},
  author        = {Minae Kwon and Sang Michael Xie and Kalesha Bullard and Dorsa Sadigh},
  year          = {2023},
  eprint        = {2303.00001},
  archivePrefix = {arXiv},
  primaryClass  = {cs.LG},
  url           = {https://arxiv.org/abs/2303.00001}
}

@misc{ma2023eureka,
  title         = {Eureka: Human-Level Reward Design via Coding Large Language Models},
  author        = {Yecheng Jason Ma and William Liang and Guanzhi Wang and De-An Huang and Osbert Bastani and Dinesh Jayaraman and Yuke Zhu and Linxi Fan and Anima Anandkumar},
  year          = {2023},
  eprint        = {2310.12931},
  archivePrefix = {arXiv},
  primaryClass  = {cs.RO},
  url           = {https://arxiv.org/abs/2310.12931}
}

@misc{qu2025rladtrainingllmsdiscover,
      title={RLAD: Training LLMs to Discover Abstractions for Solving Reasoning Problems},
      author={Yuxiao Qu and Anikait Singh and Yoonho Lee and Amrith Setlur and Ruslan Salakhutdinov and Chelsea Finn and Aviral Kumar},
      year={2025},
      eprint={2510.02263},
      archivePrefix={arXiv},
      primaryClass={cs.AI},
      url={https://arxiv.org/abs/2510.02263},
}

@misc{shenfeld2026selfdistillationenablescontinuallearning,
      title={Self-Distillation Enables Continual Learning},
      author={Idan Shenfeld and Mehul Damani and Jonas Hübotter and Pulkit Agrawal},
      year={2026},
      eprint={2601.19897},
      archivePrefix={arXiv},
      primaryClass={cs.LG},
      url={https://arxiv.org/abs/2601.19897},
}

@inproceedings{ng1999policy,
  title={Policy invariance under reward transformations: Theory and application to reward shaping},
  author={Ng, Andrew Y and Harada, Daishi and Russell, Stuart},
  booktitle={Icml},
  volume={99},
  pages={278--287},
  year={1999},
  organization={Citeseer}
}

@inproceedings{audibert2010best,
  title={Best arm identification in multi-armed bandits},
  author={Audibert, Jean-Yves and Bubeck, S{\'e}bastien and Munos, R{\'e}mi},
  booktitle={COLT-23th Conference on learning theory-2010},
  pages={13--p},
  year={2010}
}

@misc{gulcehre2023reinforcedselftrainingrestlanguage,
      title={Reinforced Self-Training (ReST) for Language Modeling},
      author={Caglar Gulcehre and Tom Le Paine and Srivatsan Srinivasan and Ksenia Konyushkova and Lotte Weerts and Abhishek Sharma and Aditya Siddhant and Alex Ahern and Miaosen Wang and Chenjie Gu and Wolfgang Macherey and Arnaud Doucet and Orhan Firat and Nando de Freitas},
      year={2023},
      eprint={2308.08998},
      archivePrefix={arXiv},
      primaryClass={cs.CL},
      url={https://arxiv.org/abs/2308.08998},
}

@misc{shao2024deepseekmathpushinglimitsmathematical,
      title={DeepSeekMath: Pushing the Limits of Mathematical Reasoning in Open Language Models},
      author={Zhihong Shao and Peiyi Wang and Qihao Zhu and Runxin Xu and Junxiao Song and Xiao Bi and Haowei Zhang and Mingchuan Zhang and Y. K. Li and Y. Wu and Daya Guo},
      year={2024},
      eprint={2402.03300},
      archivePrefix={arXiv},
      primaryClass={cs.CL},
      url={https://arxiv.org/abs/2402.03300},
}

@inproceedings{kveton2021meta,
  title     = {Meta-{Thompson} Sampling},
  author    = {Kveton, Branislav and Konobeev, Mikhail and
               Zaheer, Manzil and Hsu, Chih-Wei and
               Mladenov, Martin and Boutilier, Craig and
               Szepesv{\'a}ri, Csaba},
  booktitle = {Proceedings of the 38th International Conference
               on Machine Learning},
  series    = {Proceedings of Machine Learning Research},
  volume    = {139},
  pages     = {5884--5893},
  year      = {2021},
  url       = {https://proceedings.mlr.press/v139/kveton21a.html}
}

@inproceedings{simchowitz2021bayesian,
  title     = {Bayesian Decision-Making under Misspecified Priors
               with Applications to Meta-Learning},
  author    = {Simchowitz, Max and Tosh, Christopher and
               Krishnamurthy, Akshay and Hsu, Daniel J. and
               Lykouris, Thodoris and Dud{\'i}k, Miroslav and
               Schapire, Robert E.},
  booktitle = {Advances in Neural Information Processing Systems},
  volume    = {34},
  pages     = {26382--26394},
  year      = {2021},
  url       = {https://proceedings.neurips.cc/paper_files/paper/2021/hash/ddcbe25988981920c872c1787382f04d-Abstract.html}
}

@inproceedings{hsieh2023thompson,
  title     = {Thompson Sampling with Diffusion Generative Prior},
  author    = {Hsieh, Yu-Guan and Kasiviswanathan, Shiva and
               Kveton, Branislav and Bl{\"o}baum, Patrick},
  booktitle = {Proceedings of the 40th International Conference
               on Machine Learning},
  series    = {Proceedings of Machine Learning Research},
  volume    = {202},
  pages     = {13434--13468},
  year      = {2023},
  url       = {https://proceedings.mlr.press/v202/hsieh23a.html}
}

@inproceedings{swersky2013multitask,
  title     = {Multi-Task Bayesian Optimization},
  author    = {Swersky, Kevin and Snoek, Jasper and Adams, Ryan P.},
  booktitle = {Advances in Neural Information Processing Systems},
  volume    = {26},
  publisher = {Curran Associates, Inc.},
  year      = {2013},
  url       = {https://proceedings.neurips.cc/paper_files/paper/2013/hash/f33ba15effa5c10e873bf3842afb46a6-Abstract.html}
}

@article{wang2024pretrained,
  title   = {Pre-trained Gaussian Processes for Bayesian Optimization},
  author  = {Wang, Zi and Dahl, George E. and Swersky, Kevin and
             Lee, Chansoo and Nado, Zachary and Gilmer, Justin and
             Snoek, Jasper and Ghahramani, Zoubin},
  journal = {Journal of Machine Learning Research},
  volume  = {25},
  number  = {212},
  pages   = {1--83},
  year    = {2024},
  url     = {https://jmlr.org/papers/v25/23-0269.html}
}

@article{azizi2023meta,
  title   = {Meta-Learning for Simple Regret Minimization},
  author  = {Azizi, Javad and Kveton, Branislav and
             Ghavamzadeh, Mohammad and Katariya, Sumeet},
  journal = {Proceedings of the AAAI Conference on Artificial Intelligence},
  volume  = {37},
  number  = {6},
  pages   = {6709--6717},
  year    = {2023},
  doi     = {10.1609/aaai.v37i6.25823},
  url     = {https://ojs.aaai.org/index.php/AAAI/article/view/25823}
}

@book{rasmussen2006gaussian,
  title     = {Gaussian Processes for Machine Learning},
  author    = {Rasmussen, Carl Edward and Williams, Christopher K. I.},
  publisher = {MIT Press},
  year      = {2006},
  isbn      = {9780262182539},
  url       = {https://gaussianprocess.org/gpml/}
}

@misc{openai2024learning,
  author       = {{OpenAI}},
  title        = {Learning to Reason with {LLMs}},
  year         = {2024},
  month        = sep,
  day          = {12},
  url          = {https://openai.com/index/learning-to-reason-with-llms/},
  urldate      = {2026-09-03}
}

@inproceedings{zahavy2026position,
  title     = {Position: {LLMs} Can't Jump},
  author    = {Zahavy, Tom},
  booktitle = {Forty-Third International Conference on Machine Learning Position Paper Track},
  year      = {2026},
  month     = jul,
  address   = {Seoul, South Korea},
  note      = {Poster presentation},
  url       = {https://icml.cc/virtual/2026/poster/67091}
}

@misc{song2026expandingcapabilitiesreinforcementlearning,
      title={Expanding the Capabilities of Reinforcement Learning via Text Feedback},
      author={Yuda Song and Lili Chen and Fahim Tajwar and Remi Munos and Deepak Pathak and J. Andrew Bagnell and Aarti Singh and Andrea Zanette},
      year={2026},
      eprint={2602.02482},
      archivePrefix={arXiv},
      primaryClass={cs.LG},
      url={https://arxiv.org/abs/2602.02482},
}

@misc{yuksekgonul2026learningdiscovertesttime,
      title={Learning to Discover at Test Time},
      author={Mert Yuksekgonul and Daniel Koceja and Xinhao Li and Federico Bianchi and Jed McCaleb and Xiaolong Wang and Jan Kautz and Yejin Choi and James Zou and Carlos Guestrin and Yu Sun},
      year={2026},
      eprint={2601.16175},
      archivePrefix={arXiv},
      primaryClass={cs.LG},
      url={https://arxiv.org/abs/2601.16175},
}

@misc{novikov2025alphaevolvecodingagentscientific,
      title={AlphaEvolve: A coding agent for scientific and algorithmic discovery},
      author={Alexander Novikov and Ngân Vũ and Marvin Eisenberger and Emilien Dupont and Po-Sen Huang and Adam Zsolt Wagner and Sergey Shirobokov and Borislav Kozlovskii and Francisco J. R. Ruiz and Abbas Mehrabian and M. Pawan Kumar and Abigail See and Swarat Chaudhuri and George Holland and Alex Davies and Sebastian Nowozin and Pushmeet Kohli and Matej Balog},
      year={2025},
      eprint={2506.13131},
      archivePrefix={arXiv},
      primaryClass={cs.AI},
      url={https://arxiv.org/abs/2506.13131},
}

@misc{jackson2026realtimerl,
  author       = {Jackson, Jacob and Trapani, Ben and Wang, Nathan and Zhu, Wanqi},
  title        = {Improving {Composer} through real-time {RL}},
  howpublished = {Cursor Blog},
  year         = {2026},
  month        = mar,
  url          = {https://cursor.com/blog/real-time-rl-for-composer},
  note         = {Published March 26, 2026}
}

@misc{arora2025healthbenchevaluatinglargelanguage,
      title={HealthBench: Evaluating Large Language Models Towards Improved Human Health},
      author={Rahul K. Arora and Jason Wei and Rebecca Soskin Hicks and Preston Bowman and Joaquin Quiñonero-Candela and Foivos Tsimpourlas and Michael Sharman and Meghan Shah and Andrea Vallone and Alex Beutel and Johannes Heidecke and Karan Singhal},
      year={2025},
      eprint={2505.08775},
      archivePrefix={arXiv},
      primaryClass={cs.CL},
      url={https://arxiv.org/abs/2505.08775},
}

@inproceedings{pryzant2023protegi,
  title = {{Automatic Prompt Optimization with "Gradient Descent" and Beam Search}},
  author = {Reid Pryzant and Dan Iter and Jerry Li and Yin Lee and Chenguang Zhu and Michael Zeng},
  booktitle = {Proceedings of the 2023 Conference on Empirical Methods in Natural Language Processing},
  year = {2023},
  doi = {10.18653/v1/2023.emnlp-main.494},
  publisher = {Association for Computational Linguistics},
  url = {https://aclanthology.org/2023.emnlp-main.494/},
  eprint = {2305.03495},
  archivePrefix = {arXiv}
}

@inproceedings{yang2024opro,
  title = {{Large Language Models as Optimizers}},
  author = {Chengrun Yang and Xuezhi Wang and Yifeng Lu and Hanxiao Liu and Quoc V. Le and Denny Zhou and Xinyun Chen},
  booktitle = {International Conference on Learning Representations},
  year = {2024},
  url = {https://proceedings.iclr.cc/paper_files/paper/2024/hash/3339f19c5fcee3ad74502947a32be9e6-Abstract-Conference.html},
  eprint = {2309.03409},
  archivePrefix = {arXiv}
}

@inproceedings{fernando2024promptbreeder,
  title = {{Promptbreeder: Self-Referential Self-Improvement Via Prompt Evolution}},
  author = {Chrisantha Fernando and Dylan Sunil Banarse and Henryk Michalewski and Simon Osindero and Tim Rockt{\"a}schel},
  booktitle = {Proceedings of the 41st International Conference on Machine Learning},
  year = {2024},
  volume = {235},
  pages = {13481--13544},
  series = {Proceedings of Machine Learning Research},
  publisher = {PMLR},
  url = {https://proceedings.mlr.press/v235/fernando24a.html},
  eprint = {2309.16797},
  archivePrefix = {arXiv}
}

@inproceedings{agrawal2026gepa,
  title = {{GEPA: Reflective Prompt Evolution Can Outperform Reinforcement Learning}},
  author = {Lakshya A Agrawal and Shangyin Tan and Dilara Soylu and Noah Ziems and Rishi Khare and Krista Opsahl-Ong and Arnav Singhvi and Herumb Shandilya and Michael J Ryan and Meng Jiang and Christopher Potts and Koushik Sen and Alex Dimakis and Ion Stoica and Dan Klein and Matei Zaharia and Omar Khattab},
  booktitle = {International Conference on Learning Representations},
  year = {2026},
  url = {https://proceedings.iclr.cc/paper_files/paper/2026/hash/0e9e708b6f48e14fd0ac29e167413f76-Abstract-Conference.html},
  eprint = {2507.19457},
  archivePrefix = {arXiv}
}

@inproceedings{kim2024prometheus,
  title = {{Prometheus: Inducing Fine-grained Evaluation Capability in Language Models}},
  author = {Seungone Kim and Jay Shin and Yejin Cho and Joel Jang and Shayne Longpre and Hwaran Lee and Sangdoo Yun and Ryan S. Shin and Sungdong Kim and James Thorne and Minjoon Seo},
  booktitle = {International Conference on Learning Representations},
  year = {2024},
  url = {https://proceedings.iclr.cc/paper_files/paper/2024/hash/803485352e61e3ebf41221e4776c9fd4-Abstract-Conference.html},
  eprint = {2310.08491},
  archivePrefix = {arXiv}
}

@inproceedings{liu2026openrubrics,
  title = {{OpenRubrics: Towards Scalable Synthetic Rubric Generation for Reward Modeling and LLM Alignment}},
  author = {Tianci Liu and Ran Xu and Tony Yu and Ilgee Hong and Carl Yang and Tuo Zhao and Haoyu Wang},
  booktitle = {Proceedings of the 64th Annual Meeting of the Association for Computational Linguistics (Volume 1: Long Papers)},
  year = {2026},
  pages = {17417--17437},
  doi = {10.18653/v1/2026.acl-long.791},
  publisher = {Association for Computational Linguistics},
  url = {https://aclanthology.org/2026.acl-long.791/},
  eprint = {2510.07743},
  archivePrefix = {arXiv}
}

@inproceedings{finn2016guidedcost,
  title = {{Guided Cost Learning: Deep Inverse Optimal Control via Policy Optimization}},
  author = {Chelsea Finn and Sergey Levine and Pieter Abbeel},
  booktitle = {Proceedings of the 33rd International Conference on Machine Learning},
  year = {2016},
  volume = {48},
  pages = {49--58},
  series = {Proceedings of Machine Learning Research},
  publisher = {PMLR},
  url = {https://proceedings.mlr.press/v48/finn16.html},
  eprint = {1603.00448},
  archivePrefix = {arXiv}
}

@inproceedings{fu2018airl,
  title = {{Learning Robust Rewards with Adversarial Inverse Reinforcement Learning}},
  author = {Justin Fu and Katie Luo and Sergey Levine},
  booktitle = {International Conference on Learning Representations},
  year = {2018},
  url = {https://arxiv.org/abs/1710.11248},
  eprint = {1710.11248},
  archivePrefix = {arXiv}
}

@inproceedings{xie2024text2reward,
  title = {{Text2Reward: Reward Shaping with Language Models for Reinforcement Learning}},
  author = {Tianbao Xie and Siheng Zhao and Chen Wu and Yitao Liu and Qian Luo and Victor Zhong and Yanchao Yang and Tao Yu},
  booktitle = {International Conference on Learning Representations},
  year = {2024},
  url = {https://proceedings.iclr.cc/paper_files/paper/2024/hash/9941833e8327910ef25daeb9005e4748-Abstract-Conference.html},
  eprint = {2309.11489},
  archivePrefix = {arXiv}
}

@misc{viswanathan2025checklistsbetterrewardmodels,
      title={Checklists Are Better Than Reward Models For Aligning Language Models},
      author={Vijay Viswanathan and Yanchao Sun and Shuang Ma and Xiang Kong and Meng Cao and Graham Neubig and Tongshuang Wu},
      year={2025},
      eprint={2507.18624},
      archivePrefix={arXiv},
      primaryClass={cs.CL},
      url={https://arxiv.org/abs/2507.18624},
}

@misc{poddar2024personalizingreinforcementlearninghuman,
      title={Personalizing Reinforcement Learning from Human Feedback with Variational Preference Learning},
      author={Sriyash Poddar and Yanming Wan and Hamish Ivison and Abhishek Gupta and Natasha Jaques},
      year={2024},
      eprint={2408.10075},
      archivePrefix={arXiv},
      primaryClass={cs.LG},
      url={https://arxiv.org/abs/2408.10075},
}

@misc{gao2023palprogramaidedlanguagemodels,
      title={PAL: Program-aided Language Models},
      author={Luyu Gao and Aman Madaan and Shuyan Zhou and Uri Alon and Pengfei Liu and Yiming Yang and Jamie Callan and Graham Neubig},
      year={2023},
      eprint={2211.10435},
      archivePrefix={arXiv},
      primaryClass={cs.CL},
      url={https://arxiv.org/abs/2211.10435},
}

@misc{mahan2024generativerewardmodels,
      title={Generative Reward Models},
      author={Dakota Mahan and Duy Van Phung and Rafael Rafailov and Chase Blagden and Nathan Lile and Louis Castricato and Jan-Philipp Fränken and Chelsea Finn and Alon Albalak},
      year={2024},
      eprint={2410.12832},
      archivePrefix={arXiv},
      primaryClass={cs.LG},
      url={https://arxiv.org/abs/2410.12832},
}

@misc{zhang2025generativeverifiersrewardmodeling,
      title={Generative Verifiers: Reward Modeling as Next-Token Prediction},
      author={Lunjun Zhang and Arian Hosseini and Hritik Bansal and Mehran Kazemi and Aviral Kumar and Rishabh Agarwal},
      year={2025},
      eprint={2408.15240},
      archivePrefix={arXiv},
      primaryClass={cs.LG},
      url={https://arxiv.org/abs/2408.15240},
}

@misc{sorensen2024roadmappluralisticalignment,
      title={A Roadmap to Pluralistic Alignment},
      author={Taylor Sorensen and Jared Moore and Jillian Fisher and Mitchell Gordon and Niloofar Mireshghallah and Christopher Michael Rytting and Andre Ye and Liwei Jiang and Ximing Lu and Nouha Dziri and Tim Althoff and Yejin Choi},
      year={2024},
      eprint={2402.05070},
      archivePrefix={arXiv},
      primaryClass={cs.AI},
      url={https://arxiv.org/abs/2402.05070},
}

@inproceedings{adelani2025irokobench,
  title = {{IrokoBench}: A New Benchmark for {African} Languages in the Age of Large Language Models},
  author = {Adelani, David Ifeoluwa and Ojo, Jessica and Azime, Israel Abebe and Zhuang, Jian Yun and Alabi, Jesujoba Oluwadara and He, Xuanli and Ochieng, Millicent and Hooker, Sara and Bukula, Andiswa and Lee, En-Shiun Annie and Chukwuneke, Chiamaka Ijeoma and Buzaaba, Happy and Sibanda, Blessing Kudzaishe and Kalipe, Godson Koffi and Mukiibi, Jonathan and Kabongo Kabenamualu, Salomon and Yuehgoh, Foutse and Setaka, Mmasibidi and Ndolela, Lolwethu and Odu, Nkiruka and Mabuya, Rooweither and Osei, Salomey and Muhammad, Shamsuddeen Hassan and Samb, Sokhar and Guge, Tadesse Kebede and Sherman, Tombekai Vangoni and Stenetorp, Pontus},
  booktitle = {Proceedings of the 2025 Conference of the Nations of the Americas Chapter of the Association for Computational Linguistics: Human Language Technologies (Volume 1: Long Papers)},
  year = {2025},
  pages = {2732--2757},
  publisher = {Association for Computational Linguistics},
  doi = {10.18653/v1/2025.naacl-long.139},
  url = {https://aclanthology.org/2025.naacl-long.139/}
}

@inproceedings{ojo2025afrobench,
  title = {{AfroBench}: How Good are Large Language Models on {African} Languages?},
  author = {Ojo, Jessica and Ogundepo, Odunayo and Oladipo, Akintunde and Ogueji, Kelechi and Lin, Jimmy and Stenetorp, Pontus and Adelani, David Ifeoluwa},
  booktitle = {Findings of the Association for Computational Linguistics: ACL 2025},
  year = {2025},
  pages = {19048--19095},
  publisher = {Association for Computational Linguistics},
  doi = {10.18653/v1/2025.findings-acl.976},
  url = {https://aclanthology.org/2025.findings-acl.976/}
}

@misc{clark2018arc,
  title = {Think you have Solved Question Answering? Try {ARC}, the {AI2} Reasoning Challenge},
  author = {Peter Clark and Isaac Cowhey and Oren Etzioni and Tushar Khot and Ashish Sabharwal and Carissa Schoenick and Oyvind Tafjord},
  year = {2018},
  eprint = {1803.05457},
  archivePrefix = {arXiv},
  primaryClass = {cs.AI},
  url = {https://arxiv.org/abs/1803.05457}
}

@inproceedings{suzgun2023bbh,
  title = {Challenging {BIG-Bench} Tasks and Whether Chain-of-Thought Can Solve Them},
  author = {Mirac Suzgun and Nathan Scales and Nathanael Sch{\"a}rli and Sebastian Gehrmann and Yi Tay and Hyung Won Chung and Aakanksha Chowdhery and Quoc Le and Ed Chi and Denny Zhou and Jason Wei},
  booktitle = {Findings of the Association for Computational Linguistics: ACL 2023},
  year = {2023},
  pages = {13003--13051},
  publisher = {Association for Computational Linguistics},
  doi = {10.18653/v1/2023.findings-acl.824},
  url = {https://aclanthology.org/2023.findings-acl.824/}
}

@article{srivastava2023beyond,
  title = {Beyond the Imitation Game: Quantifying and extrapolating the capabilities of language models},
  author = {{BIG-bench authors}},
  journal = {Transactions on Machine Learning Research},
  year = {2023},
  issn = {2835-8856},
  url = {https://openreview.net/forum?id=uyTL5Bvosj}
}

@inproceedings{singh2025globalmmlu,
  title = {Global {MMLU}: Understanding and Addressing Cultural and Linguistic Biases in Multilingual Evaluation},
  author = {Singh, Shivalika and Romanou, Angelika and Fourrier, Cl{\'e}mentine and Adelani, David Ifeoluwa and Ngui, Jian Gang and Vila-Suero, Daniel and Limkonchotiwat, Peerat and Marchisio, Kelly and Leong, Wei Qi and Susanto, Yosephine and Ng, Raymond and Longpre, Shayne and Ruder, Sebastian and Ko, Wei-Yin and Bosselut, Antoine and Oh, Alice and Martins, Andre and Choshen, Leshem and Ippolito, Daphne and Ferrante, Enzo and Fadaee, Marzieh and Ermis, Beyza and Hooker, Sara},
  booktitle = {Proceedings of the 63rd Annual Meeting of the Association for Computational Linguistics (Volume 1: Long Papers)},
  year = {2025},
  pages = {18761--18799},
  publisher = {Association for Computational Linguistics},
  doi = {10.18653/v1/2025.acl-long.919},
  url = {https://aclanthology.org/2025.acl-long.919/}
}

@inproceedings{paperno2016lambada,
  title = {The {LAMBADA} dataset: Word prediction requiring a broad discourse context},
  author = {Denis Paperno and Germ{\'a}n Kruszewski and Angeliki Lazaridou and Ngoc Quan Pham and Raffaella Bernardi and Sandro Pezzelle and Marco Baroni and Gemma Boleda and Raquel Fern{\'a}ndez},
  booktitle = {Proceedings of the 54th Annual Meeting of the Association for Computational Linguistics (Volume 1: Long Papers)},
  year = {2016},
  pages = {1525--1534},
  publisher = {Association for Computational Linguistics},
  doi = {10.18653/v1/P16-1144},
  url = {https://aclanthology.org/P16-1144/}
}

@inproceedings{shi2023mgsm,
  title = {Language Models are Multilingual Chain-of-Thought Reasoners},
  author = {Freda Shi and Mirac Suzgun and Markus Freitag and Xuezhi Wang and Suraj Srivats and Soroush Vosoughi and Hyung Won Chung and Yi Tay and Sebastian Ruder and Denny Zhou and Dipanjan Das and Jason Wei},
  booktitle = {International Conference on Learning Representations},
  year = {2023},
  url = {https://openreview.net/pdf?id=fR3wGCk-IXp}
}

@inproceedings{lewis2020mlqa,
  title = {{MLQA}: Evaluating Cross-lingual Extractive Question Answering},
  author = {Patrick Lewis and Barlas Oguz and Ruty Rinott and Sebastian Riedel and Holger Schwenk},
  booktitle = {Proceedings of the 58th Annual Meeting of the Association for Computational Linguistics},
  year = {2020},
  pages = {7315--7330},
  publisher = {Association for Computational Linguistics},
  doi = {10.18653/v1/2020.acl-main.653},
  url = {https://aclanthology.org/2020.acl-main.653/}
}

@inproceedings{hendrycks2021mmlu,
  title = {Measuring Massive Multitask Language Understanding},
  author = {Dan Hendrycks and Collin Burns and Steven Basart and Andy Zou and Mantas Mazeika and Dawn Song and Jacob Steinhardt},
  booktitle = {International Conference on Learning Representations},
  year = {2021},
  url = {https://arxiv.org/abs/2009.03300}
}

@inproceedings{gema2025mmluredux,
  title = {Are We Done with {MMLU}?},
  author = {Gema, Aryo Pradipta and Leang, Joshua Ong Jun and Hong, Giwon and Devoto, Alessio and Mancino, Alberto Carlo Maria and Saxena, Rohit and He, Xuanli and Zhao, Yu and Du, Xiaotang and Ghasemi Madani, Mohammad Reza and Barale, Claire and McHardy, Robert and Harris, Joshua and Kaddour, Jean and Van Krieken, Emile and Minervini, Pasquale},
  booktitle = {Proceedings of the 2025 Conference of the Nations of the Americas Chapter of the Association for Computational Linguistics: Human Language Technologies (Volume 1: Long Papers)},
  year = {2025},
  pages = {5069--5096},
  publisher = {Association for Computational Linguistics},
  doi = {10.18653/v1/2025.naacl-long.262},
  url = {https://aclanthology.org/2025.naacl-long.262/}
}

@inproceedings{xuan2025mmluprox,
  title = {{MMLU-ProX}: A Multilingual Benchmark for Advanced Large Language Model Evaluation},
  author = {Xuan, Weihao and Yang, Rui and Qi, Heli and Zeng, Qingcheng and Xiao, Yunze and Feng, Aosong and Liu, Dairui and Xing, Yun and Wang, Junjue and Gao, Fan and Lu, Jinghui and Jiang, Yuang and Li, Huitao and Li, Xin and Yu, Kunyu and Dong, Ruihai and Gu, Shangding and Li, Yuekang and Xie, Xiaofei and Juefei-Xu, Felix and Khomh, Foutse and Yoshie, Osamu and Chen, Qingyu and Teodoro, Douglas and Liu, Nan and Goebel, Randy and Ma, Lei and Marrese-Taylor, Edison and Lu, Shijian and Iwasawa, Yusuke and Matsuo, Yutaka and Li, Irene},
  booktitle = {Proceedings of the 2025 Conference on Empirical Methods in Natural Language Processing},
  year = {2025},
  pages = {1513--1532},
  publisher = {Association for Computational Linguistics},
  doi = {10.18653/v1/2025.emnlp-main.79},
  url = {https://aclanthology.org/2025.emnlp-main.79/}
}

@article{jumelet2026multiblimp,
  title = {{MultiBLiMP} 1.0: A Massively Multilingual Benchmark of Linguistic Minimal Pairs},
  author = {Jumelet, Jaap and Weissweiler, Leonie and Nivre, Joakim and Bisazza, Arianna},
  journal = {Transactions of the Association for Computational Linguistics},
  volume = {14},
  year = {2026},
  pages = {193--216},
  publisher = {MIT Press},
  doi = {10.1162/tacl.a.600},
  url = {https://aclanthology.org/2026.tacl-1.10/}
}

@inproceedings{lai2023okapi,
  title = {{Okapi}: Instruction-tuned Large Language Models in Multiple Languages with Reinforcement Learning from Human Feedback},
  author = {Lai, Viet and Nguyen, Chien and Ngo, Nghia and Nguyen, Thuat and Dernoncourt, Franck and Rossi, Ryan and Nguyen, Thien},
  booktitle = {Proceedings of the 2023 Conference on Empirical Methods in Natural Language Processing: System Demonstrations},
  year = {2023},
  pages = {318--327},
  publisher = {Association for Computational Linguistics},
  doi = {10.18653/v1/2023.emnlp-demo.28},
  url = {https://aclanthology.org/2023.emnlp-demo.28/}
}

@inproceedings{artetxe2020xquad,
  title = {On the Cross-lingual Transferability of Monolingual Representations},
  author = {Mikel Artetxe and Sebastian Ruder and Dani Yogatama},
  booktitle = {Proceedings of the 58th Annual Meeting of the Association for Computational Linguistics},
  year = {2020},
  pages = {4623--4637},
  publisher = {Association for Computational Linguistics},
  doi = {10.18653/v1/2020.acl-main.421},
  url = {https://aclanthology.org/2020.acl-main.421/}
}
